\RequirePackage{fix-cm}
\documentclass[10pt,letterpaper,twocolumn]{article}

\usepackage[T1]{fontenc}
\usepackage{tgtermes}
\usepackage[scaled=0.92]{helvet}
\usepackage{amsmath,amssymb,amsfonts}
\AddToHook{env/align/begin}{\small}
\usepackage{textcomp}
\usepackage{graphicx}
\usepackage{booktabs,multirow,tabularx,array,mathtools}
\usepackage{xcolor}
\usepackage[letterpaper,textwidth=177.53mm,textheight=672pt,top=20mm,headheight=0pt,headsep=0pt,footskip=26pt,columnsep=6.95mm]{geometry}
\usepackage{titlesec}
\usepackage{caption}
\usepackage{enumitem}
\usepackage{microtype}
\usepackage{cite}
\usepackage{xurl}
\usepackage[hidelinks,bookmarksnumbered=true]{hyperref}
\graphicspath{{figures/}}
\setlist{leftmargin=1.35em,nosep,topsep=3pt}

\definecolor{ink}{HTML}{13587C}
\newcommand{\sectionfont}{\normalfont\sffamily\bfseries\color{ink}\fontsize{10}{12}\selectfont\raggedright}
\renewcommand{\thesection}{\Roman{section}}

\titleformat{\section}[block]{\sectionfont}{\thesection.}{0.45em}{\MakeUppercase}
\titleformat{\subsection}[block]{\normalfont\sffamily\bfseries\itshape\fontsize{9.5}{11.5}\selectfont\raggedright}{\Alph{subsection}.}{0.45em}{}
\titlespacing*{\section}{0pt}{12pt plus 2pt minus 1pt}{2pt}
\titlespacing*{\subsection}{0pt}{10pt plus 2pt minus 1pt}{2pt}
\newcommand{\PARstart}[2]{#1#2}

\newcommand{\authorrefmark}[1]{\textsuperscript{#1}}
\newcommand{\address}[2][]{\par\noindent\textsuperscript{#1}#2\par}
\newcommand{\corresp}[1]{\par\smallskip\noindent #1}
\newcommand{\tfootnote}[1]{\par\noindent #1}
\renewenvironment{abstract}{\par\noindent\textcolor{ink}{\sffamily\bfseries Abstract}\quad}{\par}
\newenvironment{keywords}{\par\noindent\textcolor{ink}{\sffamily\bfseries Index terms}\quad}{\par}

\makeatletter
\renewcommand{\maketitle}{%
  {\centering
   \parbox{0.818\linewidth}{\centering\sffamily\bfseries\color{ink}\fontsize{22}{25}\selectfont\@title\par}\par
   \vspace{11pt}
   {\fontsize{11}{13}\selectfont\bfseries\@author\par}}%
  \vspace{1pt}}
\makeatother

\hypersetup{pdftitle={Contact-Aware Neural Reduced Dynamics for Robot Policy Learning},
  pdfauthor={Harry Zhang, Hongyu Wang, Kyle Arron Sha, Hanwen Wang, Yourong Zang, Dan Negrut}}

\newcolumntype{L}[1]{>{\raggedright\arraybackslash}p{#1}}
\newcolumntype{C}[1]{>{\centering\arraybackslash}p{#1}}
\newcolumntype{Y}{>{\raggedright\arraybackslash}X}

\newcommand{\dt}{\Delta t}
\newcommand{\fcore}{f^{\mathrm{core}}_{\theta}}
\newcommand{\fcol}{f^{\mathrm{col}}_{\theta}}
\newcommand{\fcon}{f^{\mathrm{con}}_{\theta}}

\title{Contact-Aware Neural Reduced Dynamics for Robot Policy Learning}

\author{Harry Zhang\authorrefmark{1},
Hongyu Wang\authorrefmark{2},
Kyle Arron Sha\authorrefmark{3},
Hanwen Wang\authorrefmark{1},
Yourong Zang\authorrefmark{4},
and Dan Negrut\authorrefmark{1}}

\begin{document}
\twocolumn[{%
\maketitle
\begin{center}
\begin{minipage}{0.97\textwidth}
{\centering\fontsize{7.8}{9.6}\selectfont
\address[1]{Department of Mechanical Engineering, University of Wisconsin--Madison,
Madison, WI 53706 USA \\(e-mail: hzhang699@wisc.edu; hwang2446@wisc.edu; negrut@wisc.edu)}
\address[2]{Department of Electrical and Computer Engineering, University of Wisconsin--Madison, Madison, WI 53706 USA (e-mail: hwang2487@wisc.edu)}
\address[3]{Department of Computer Sciences, University of Wisconsin--Madison, Madison, WI 53706 USA (e-mail: kasha2@wisc.edu)}
\address[4]{Department of Mathematics, University of Wisconsin--Madison, Madison, WI 53706 USA (e-mail: yourong.zang@wisc.edu)}
\corresp{Corresponding author: Dan Negrut (e-mail: negrut@wisc.edu).}
\tfootnote{This work was supported in part by the U.S. National Science Foundation under Grant CMMI-2153855.}\par}
\vspace{12pt}
{\color{ink}\hrule height 0.45pt}
\vspace{8pt}
\begin{abstract}
Neural reduced dynamics (NRD), a scalable alternative to numerical solvers for robot policy training, distill a source simulator into a reduced-state model, frozen and batched on one graphics processor to train policies; the source simulator or robot judges them. Switching contacts make this distillation hard, and a policy can exploit a model that gets them wrong. We present a contact-aware NRD whose step follows a numerical contact solver: a core network predicts each body's free motion, a collision network decides which candidate pairs touch, and a contact network adds a velocity correction per active pair. On six systems, we compare it with same-size single networks and a three-network multilayer-perceptron model. In pool, before any impact, single networks shift the resting ball to the side to which the impact will push it in 83--84\% of shots. Three-network models, with a median position error of 0.0004~mm, do so in 50\%, the share of a drift that ignores the shot. Pick-and-place state policies trained in the three-Transformer NRD solve 251--253 of 256 MuJoCo development tasks, against about 30 at most for single networks and at most 5 for the three-network multilayer-perceptron model. For humanoid walking, a single Transformer has lower open-loop error than three. A camera policy trained on NRD-rendered images placed a cube in 36 of 50 real-arm trials. On a real quadruped commanded sideways at 0.5~m/s, four policies fine-tuned in NRDs fitted to two simulators crossed 1.2~m of sand in 2.4--5.3~s, against 5.8--7.2~s before fine-tuning.
\end{abstract}

\smallskip
\vspace{8pt}
{\color{ink}\hrule height 0.45pt}
\end{minipage}
\end{center}
\vspace{3pt}
}]

\section{Introduction}
\label{sec:introduction}

\PARstart{R}{einforcement} learning (RL) for locomotion can involve over a billion simulation samples~\cite{rudin2022minutes}, and graphics processing unit (GPU) simulators deliver them for rigid-body scenes in thousands of worlds per step~\cite{makoviychukIsaac2021,isaaclab2025,mujoco_playground_2025,mujocowarp2025,genesisSimulator,zakka2026mjlab}. Learned dynamics models serve as training environments for legged robots~\cite{xu2025nerd,liao2026supermimic}. A learned model also supplies many independent training worlds from simulators that advance one scene per run. Multibody solvers with microsecond steps and the GPU-accelerated continuum model of granular soil in Project Chrono~\cite{chronoOverview2016,Huzaifa2026CRM} resolve contact with the fidelity against which a controller must be judged, but in our setup they advance one scene per run. A learned model turns their recorded trajectories into a vectorized environment, and a policy-training stack written against the learned model carries over from one source simulator to another.

Neural reduced dynamics (NRD) follow this route~\cite{harryNeDM2026}. Trajectories of a source simulator are distilled into a learned model of a task-specific reduced state, the poses and velocities of the moving bodies of the task. The model is frozen, replicated thousands of times on one GPU, and used as the environment in which a policy is trained. The policy then returns to the source simulator for validation. Our earlier NRDs modeled wheeled and tracked vehicles and an arm in free space. The vehicle models captured aggregate terrain interactions without modeling individual contact switches. Switching contacts can make the map from one state to the next discontinuous. Impacts occupy a small share of the training steps but decide the rest of the trajectory. A missed, extra, or late contact event leaves an error that later steps cannot undo.

In the pool system of this paper, a ball at rest should not move until it is hit. Yet before the earliest contact of any of the 4,800 test shots, one-network models had already shifted the resting ball toward the side to which the coming impact would push it, in 83--84\% of the shots. The shift is small, 0.04 to 0.18~mm at the median, but its side shows what these models learned: the approach of one ball already moves the other. A policy optimized against a learned model can exploit the model's errors~\cite{janner2019mbpo}, so the consequential test of a learned simulator is what its policies do when they return to a physics simulator or to a robot.

\begin{figure*}[t]
  \centering
  \includegraphics[width=\textwidth]{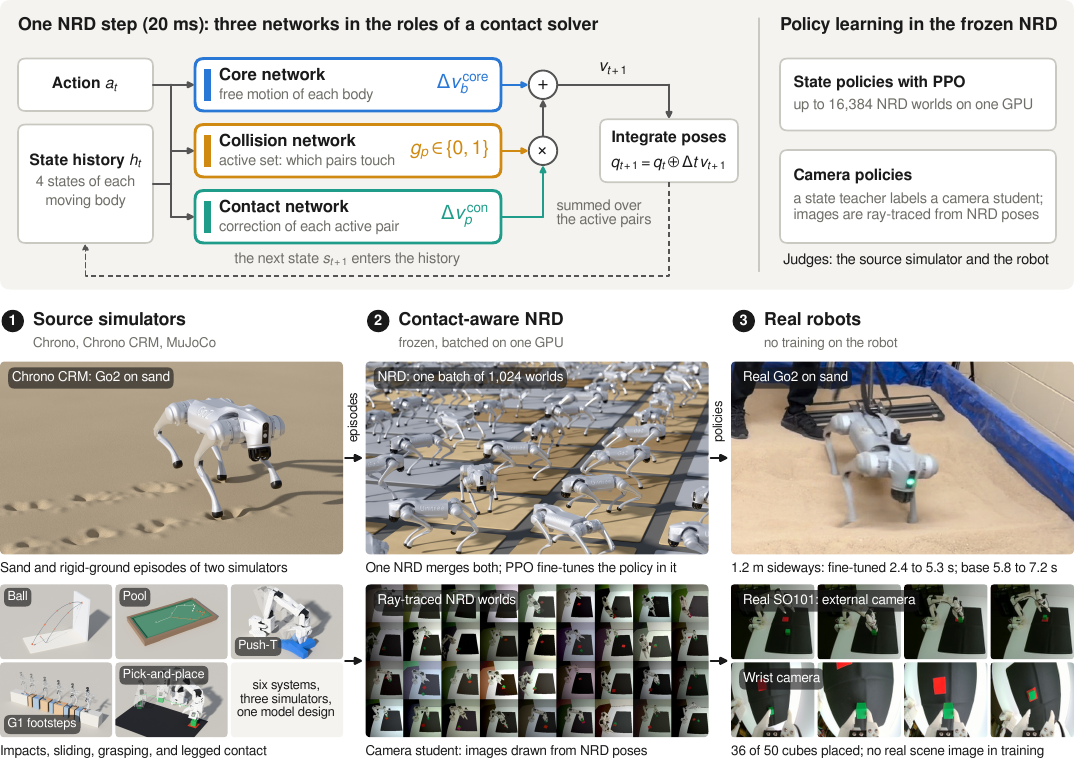}
  \caption{Contact-aware NRD. Top: one NRD step and the two policy-learning paths. Bottom, upper row, Go2 on sand: the
  Chrono CRM image, the NRD worlds, and the video frame show the released policy, fine-tuned in the NRD with three
  Transformer networks (Sec.~\ref{subsec:go2}). The times under the video frame are those in which the four fine-tuned policies and the base policy crossed 1.2~m of sand sideways in the robot test. The
  tiles under the NRD robots only mark each world's ground code, the NRD input that describes the ground (gray: rigid ground;
  beige: sand). Lower row: the other
  five systems, ray-traced NRD worlds of the camera student, and the student's camera images on the real arm.}
  \label{fig:method}
\end{figure*}

This paper presents a contact-aware NRD that divides each model step by physical role, as a numerical contact solver does (Fig.~\ref{fig:method}, Sec.~\ref{subsec:solver}). A core network predicts how the velocity of each moving body changes without switching contacts. A collision network decides, for every candidate contact pair, whether the pair is in contact. Its decision acts as an on/off switch for the pair. A contact network predicts the velocity change of the bodies of each active pair (a pair whose switch is on), and these changes add to the core prediction. The three networks are Transformer encoders~\cite{vaswani2017attention} of the same size. Each system has its own fitted model.

State policies, which observe the state of the system rather than images, are trained with proximal policy optimization (PPO)~\cite{schulman2017proximal} in up to 16,384 batched copies of the NRD. Camera policies are trained by distilling a state teacher~\cite{chen2020learningbycheating}, a PPO policy that observes privileged quantities such as object poses, into an image-based student that sees camera images and joint readings, using dataset aggregation (DAgger)~\cite{ross2011dagger}.

We fit the design to six systems: a bouncing ball and pool (impacts), an arm that pushes a T-shaped block (push-T; sliding), an arm that picks up a cube and places it on a plate (pick-and-place; grasping), a walking Unitree G1 humanoid (legged contact), and a Unitree Go2 quadruped on sand (granular terrain). The data come from Project Chrono, the Chrono continuum representation model (CRM) of granular soil, and MuJoCo~\cite{todorovMujoco2012}, with its GPU version MuJoCo Warp~\cite{mujocowarp2025} for the rigid ground of the Go2. On each system we compare this model, the three-Transformer NRD, with models of matched parameter count: a three-network variant in which a multilayer-perceptron (MLP) trunk replaces each Transformer encoder, and one-network models with a Transformer or an MLP trunk. In pool, the three-network models hold the median position error of the resting ball at 0.0004~mm, against 0.05~mm for the single Transformer and 0.39~mm for the single MLP. The drift of the three-network models has the same sign in all shots, and the impact pushes the ball to each side in half of the shots. This drift is thus on the side to which the impact will push the ball in 50\% of the shots, the share of a drift that ignores the shot (Sec.~\ref{subsec:arch-rest}). In pick-and-place, in open-loop windows of 1~s that start with the cube held in the gripper, the 95th-percentile error of the cube angle at the end of the window is 3.2$^\circ$ with three Transformers and 16.1$^\circ$ with one. The cube can turn in the gripper while its position error stays small, and a policy trained in such a model can then place the cube at the wrong angle. State policies trained in the three-Transformer NRD solve 251--253 of 256 pick-and-place development tasks in MuJoCo (range over three PPO seeds). The development tasks are a fixed task set used during the study, not a sealed test. A sealed test is run once, under a rule fixed before the test, from start states that neither training nor selection used. Policies trained in the one-network models solve about 30 at most, and those trained in the three-network MLP variant at most 5. The policy pipeline was built for the three-Transformer NRD and applied unchanged to the other models, so with this pipeline the split into three networks alone is not sufficient.

The G1 shows where the advantage of three networks ends. For walking, where foot contacts recur with the gait, a single Transformer has a lower open-loop error of the root position than three. On sand, the ranking of the Go2 models by open-loop error changes with the rollout horizon. A camera student trained on images rendered from NRD poses placed a cube in 36 of 50 stress trials on a real SO101 arm, with the cube at many positions and the plate on either side. This student was selected in a short screening trial of several candidate students on the real arm. A single Go2 NRD merges MuJoCo Warp episodes on rigid ground and Chrono CRM episodes on sand. Four policies fine-tuned in NRDs of this kind, one in the NRD of each of the four models compared above, ran on a real Go2 on sand. At a constant lateral command of 0.5~m/s, they crossed 1.2~m sideways in 2.4--5.3~s. The base policy from which they were fine-tuned took 5.8--7.2~s, and no policy fell. Five crossings and the four reversals between them took the two policies from the three-network NRDs 21~s each, the two from the one-network NRDs 28~s each, and the base policy 49~s. In a held-out suite of Chrono CRM simulations, the policy fine-tuned in the three-Transformer Go2 NRD reduced its lateral stuck time on the realistic cells of the suite to 0.213 of the base policy's value. The lateral stuck time is the part of the commanded sideways walking time in which the robot moves far slower than the command. The realistic cells are medium flat, medium uneven, and firm uneven sand, as opposed to a soft stress-test soil (Sec.~\ref{subsec:go2}).

The contributions of this paper are:
\begin{itemize}
  \item \emph{A contact-aware step for reduced dynamics.} A learned switch for each candidate pair decides when the
  pair contributes, and its contribution is a learned velocity correction that adds to the motion update of each
  body. The step needs a list of candidate pairs but no geometric collision
  query when it runs (Sec.~\ref{sec:method}).
  \item \emph{Evidence for where the three-network split pays.} A comparison of one against three networks, and of MLP against Transformer trunks, at matched parameter counts on the six systems (Sec.~\ref{sec:architecture}). Each variant is trained with its own complete recipe. The policy pipelines, built with the three-Transformer NRD, were applied to the other variants. In these tests, with three networks, a body at rest waited for its contact and a grasped cube kept its angle, and
  state policies trained in the three-Transformer NRD solved the most pick-and-place tasks in MuJoCo. For walking on
  the G1, a single Transformer has the lower
  open-loop error of the root position (95th percentile after 1~s, median over whole episodes), which bounds the claim.
  \item \emph{A control demonstration in two simulators and on two robots.} Policies trained only in frozen
  contact-aware NRDs transfer to their source simulators (push-T in Chrono, G1 footsteps in MuJoCo). A camera student trained on rendered images transfers to a real arm. On a real Go2, policies fine-tuned
  in NRDs that merge the episodes of two simulators crossed sand sideways faster than their base policy in all 20 of their crossings (Secs.~\ref{sec:policies}--\ref{sec:hardware}).
\end{itemize}

\section{Related Work}
\label{sec:related}

\subsection{Learned Simulators as Training Environments}
\label{subsec:rw-learned}

Model-based RL replaces part of the interaction with a system by experience predicted by a learned model. Probabilistic ensembles propagate model uncertainty into planning~\cite{chua2018pets}, and model-based policy optimization limits model exploitation by branching short synthetic rollouts from real states~\cite{janner2019mbpo}. World models learn latent dynamics from observations for planning or policy learning~\cite{ha2018worldmodels,hafner2019planet,hafner2020dreamer,hafner2023dreamerv3}, also on physical robots~\cite{wu2023daydreamer}. A model pretrained in simulation can adapt its dynamics component with real data~\cite{levy2026simdist}. With image inputs, the model must also learn a state representation.

In simulator distillation, the simulator exposes physically meaningful variables, and the learned model can be judged against it. Sim2Sim2Sim distills a high-fidelity vehicle simulator into a parallel learned model for driving control and evaluates the model by the policies it produces~\cite{gu2026dynamicsdistillation}. Neural Robot Dynamics (NeRD) replaces the low-level dynamics and contact solvers of an analytical simulator with a learned, robot-centric model that runs as an interchangeable backend of that simulator, and it trains policies in that neural engine~\cite{xu2025nerd}. FlashNeRD increases the throughput and long-rollout accuracy of such models~\cite{ataei2026flashnerd}. SuperMimic fits one differentiable world model of a G1 humanoid to MuJoCo Warp transitions, trains it jointly with a whole-body tracking policy, and gives the policy analytic gradients through short imagined rollouts. It reports transfer to the physical robot and a reduction of more than three orders of magnitude in GPU-hours relative to a published model-free baseline trained on different hardware and data~\cite{liao2026supermimic}. NeRD and FlashNeRD retain geometric collision detection~\cite{xu2025nerd,ataei2026flashnerd}. The contact-aware NRD replaces the whole step, including the decision of which contacts are active, and it needs a list of candidate pairs but no geometric collision query when it runs. It is used as a frozen, batched environment over complete episodes rather than inside a planner. Because its reduced state names poses and velocities rather than solver variables, one NRD can be trained on the episodes of several simulators (Sec.~\ref{subsec:go2}).

\subsection{Learning Dynamics with Contact}
\label{subsec:rw-contact}

Graph network simulators represent interactions between objects~\cite{battaglia2016interaction} or particles~\cite{sanchezgonzalez2020gns} as messages on edges and can learn discontinuous rigid contact~\cite{allen2022graphContact}. Physics-structured models take another route. ContactNets learns smooth implicit quantities, such as signed distances and contact Jacobians, from which discontinuous contact dynamics follow~\cite{Pfrommer2020ContactNetsLO}, and Bianchini et al.\ learn continuous dynamics together with such a contact model~\cite{bianchini2023simultaneous}. Jing et al.\ predict whether any fingertip will touch the object and condition the predicted object motion on that signal. They fine-tune the model on real trajectories with tactile measurements~\cite{jing2026contactaware}. Moore et al.\ control the smoothness of learned dynamics for gradient-based model-predictive control of legged robots~\cite{moore2026snsmpc}. The contact-aware NRD shares two ideas with these models: the per-pair view of graph simulators, and the separation of contact from continuous motion in the physics-structured models. It differs in three choices: contact activation is an explicit learned classifier for each pair; the response is a learned velocity change that adds to the motion of the core network; and no geometry enters the networks, so the pair identity and the motion history carry the contact information.

\subsection{GPU Simulation and Batched Rendering}
\label{subsec:rw-gpu}

GPU simulators made massively parallel RL routine for rigid-body robots~\cite{rudin2022minutes,makoviychukIsaac2021,isaaclab2025,genesisSimulator,zakka2026mjlab}. Brax uses JAX~\cite{brax-freeman2021}, and the original MuJoCo Playground implementation uses MJX~\cite{mujoco_playground_2025}. MuJoCo Warp~\cite{mujocowarp2025} and Newton~\cite{nvidiaWarpNewton2025} both build on Warp~\cite{macklin2022warp}. Project Chrono provides vehicle, multibody, and granular models~\cite{chronoOverview2016}. Its CRM treats soil as a smoothed-particle-hydrodynamics (SPH) continuum coupled to the multibody system and runs on a GPU~\cite{weiGranularSPH2021,Huzaifa2026CRM}. The Chrono simulations of this paper advance one at a time, with microsecond multibody steps or an SPH soil solve in each step, and are not available as batched many-world environments. Madrona~\cite{shacklett2023madrona} renders many worlds in one batch on a GPU~\cite{rosenzweig2024batch}, and tiled rendering in Isaac Lab~\cite{mittal2025isaaclab} supplies the images for large-scale visual sim-to-real training~\cite{he2025viral}.

\subsection{Privileged Teachers and Sim-to-Real Transfer}
\label{subsec:rw-transfer}

A policy with privileged state can teach a student that sees only onboard sensors~\cite{chen2020learningbycheating,LeeRLChallengingTerrain2020}. Online aggregation of student-visited states labeled by the teacher, as in DAgger~\cite{ross2011dagger}, keeps the student's training distribution close to its own behavior. VIRAL scales this recipe to humanoid loco-manipulation from red-green-blue (RGB) images with tiled rendering~\cite{he2025viral}. Randomized appearance and dynamics~\cite{tobin2017domain,sim2Real2018} can improve transfer to the real system. Locomotion on deformable ground has been learned with a granular contact model inside the training simulator~\cite{choi2023deformable}. The pick-and-place study of this paper follows the teacher--student recipe, but every training transition, for the teacher and for the student, comes from the NRD.

\section{Contact-Aware Neural Reduced Dynamics}
\label{sec:method}

Figure~\ref{fig:method} summarizes the pipeline.

\subsection{Contact Step of a Numerical Simulator}
\label{subsec:solver}

Numerical contact models motivate a decomposition of the velocity update into free motion and a contact correction~\cite{todorovMujoco2012,todorov2014convex}. For a first-order step in generalized velocity $v$, omitting constraints other than contact, we write
\begin{equation}
  \tilde v = v + \delta\, M^{-1} F, \qquad v^{+} = \tilde v + M^{-1} J_{\mathcal{A}}^{\top} \lambda,
  \label{eq:solver-step}
\end{equation}
where $\delta$ is the solver step, $M$ the mass matrix, $F$ the sum of actuator, applied, and passive forces minus the bias forces, and $J_{\mathcal{A}}$ the Jacobian of the contact constraints included in the solve. The impulses $\lambda$ equal the contact forces multiplied by $\delta$ in a first-order force update. A detected pair can have zero impulse. MuJoCo uses a regularized convex formulation~\cite{todorov2014convex}. Genesis also offers a MuJoCo-style convex solver~\cite{genesisSimulator}. Chrono's nonsmooth contact solver uses cone complementarity~\cite{anitescuTasora2008,TasoraAnitescuCMAME10}. This decomposition suggests three operations: a smooth free motion, a discrete decision of which pairs are active, and a velocity correction from the active pairs that adds to the free motion. The contact-aware NRD gives each of the three operations its own network: the core network learns the free motion, the collision network learns the active set, and the contact network learns the correction. In place of the coupled solve for the impulses of all active pairs, the contact network contributes one term per active pair (Sec.~\ref{subsec:step}).

\subsection{Reduced State and Step Rule}
\label{subsec:step}

The source simulator advances its full state $x_t$ under an action $a_t$. The NRD propagates a reduced state $s_t$ that lists, for each moving body $b \in \mathcal{B}$, a pose $q^b_t$ and a velocity $v^b_t$. A pose holds positions, orientations (unit quaternions), and joint angles; a velocity holds linear, angular, and joint rates. Each rate is the average rate over the last model step, of length $\dt = 20$~ms, with one exception: the angular velocity of a ball is stored as recorded, because a ball state carries no orientation. Fixed bodies, such as a floor, a wall, a cushion, or the ground, are not part of $s_t$. Each candidate contact pair $p \in \mathcal{P}$ joins a moving body with another moving body or with a fixed body. The candidate pairs of a system are listed once, in advance (Table~\ref{tab:cases}), and the step needs no geometric collision query when it runs. The model reads a history of $H = 4$ states, written as the current state and three step differences,
\begin{equation}
  h_t = \left(s_t,\; s_t - s_{t-1},\; s_{t-1} - s_{t-2},\; s_{t-2} - s_{t-3}\right).
  \label{eq:history}
\end{equation}
One NRD step is
\begin{align}
  g_{p,t} &= \mathbf{1}\!\left[\fcol(h_t, a_t;\, p) \ge 0\right], \qquad p \in \mathcal{P}, \label{eq:gate}\\
  v^b_{t+1} &= v^b_t + \fcore(h^b_t, a^b_t) + \sum_{p \in \mathcal{P}(b)} g_{p,t}\, \fcon(h_t, a_t;\, p)_b ,
  \label{eq:velocity}\\
  q^b_{t+1} &= q^b_t \oplus \dt\, v^b_{t+1}, \label{eq:integrate}
\end{align}
where $h^b_t$ and $a^b_t$ are the history and action of body $b$, $\mathcal{P}(b)$ is the set of pairs that contain $b$, and $\fcon(\cdot\,;p)_b$ is the part of the contact network's output that belongs to $b$. The collision network $\fcol$ returns one logit per pair. The operator $\oplus$ adds positions and joint angles and integrates orientations, with renormalization of each quaternion. Two pairs between the same two bodies, such as the two jaws of a gripper on one cube, have separate pair codes (learned codes that identify a pair to the networks), and their contributions add.

Splitting the step among three networks confines its discontinuity to the binary switch $g_{p,t}$, which is learned as a classification. The contact network is trained only on contact steps, so that rare impacts receive their own capacity and their own loss term. Because a rate in $s_t$ is an average over the previous step, the effect of a contact during that step is still present in the history. The collision label of a pair, the recorded target of its switch, is therefore 1 when the pair touches in the current step or in the step before.

Until the switch \eqref{eq:gate} of one of its pairs turns on, a body receives only the output of the core network in \eqref{eq:velocity}. The core network reads only the history and action of that body, so the model cannot move the body in response to another body that approaches. This isolation of a body before contact is a property of the information flow, not a guarantee of accuracy: the core prediction and the switch can still be wrong.

\subsection{Networks}
\label{subsec:networks}

The core, collision, and contact networks have the same design but share no weights. Each is a Transformer encoder~\cite{vaswani2017attention} with four pre-norm blocks, width 128, four attention heads, and a feed-forward width of 512, and has about 0.8~M parameters. Each evaluation of a network first builds a set of tokens:
\begin{itemize}
  \item a query token, a learned code for the body kind (core) or for the pair (collision and contact);
  \item for a pair with a fixed partner, a learned code that names the partner;
  \item for each body that the network reads, $H$ tokens, one for the current state and one for each step difference
  in \eqref{eq:history}, each formed by a linear map of the standardized values plus learned codes
  for the role of the body (self, partner, or other), the lag, and the body kind;
  \item for an actuated body, one token for its joint command.
\end{itemize}
Attention runs over all tokens without a causal mask, but tokens of missing history, for example at the start of an episode, are masked. The output of the query token passes through a linear head. The core network reads only its own body, whereas the collision and contact networks read the histories of all moving bodies, ordered by role. The core and contact networks also have a linear path, fitted by ridge regression, so that their Transformers learn only a residual on top of the linear prediction. The linear path of the core is fitted on contact-free steps, and that of the contact network on steps with exactly one active pair. The linear paths then continue to train together with the Transformers. No geometry enters any network: the pair code, the partner code, and the recent motion of the bodies carry the information about contact.

\subsection{Training and Checkpoint Selection}
\label{subsec:training}

The networks are trained in three stages on episodes of the source simulator, with recorded contact labels for each pair.
\begin{enumerate}
  \item \emph{Core start point.} A ridge fit gives the linear path of the core (Sec.~\ref{subsec:networks}).
  \item \emph{Collision network.} The collision network is trained alone with a binary cross-entropy loss on contact
  steps, on steps within 50~ms of a contact, and on random steps, with noise and dropout applied to the history. It is
  then frozen, except in the pick-and-place and Go2 NRDs, in which it keeps training in stage 3.
  \item \emph{Core and contact networks.} The two networks are trained together with three losses: the one-step error
  of the core, the one-step error on contact steps with the switches set to their recorded values, and a Huber loss on free rollouts. In a free rollout, the model advances its own predicted states under the recorded actions, over a horizon that grows from 0.1~s to 1~s during training. Each loss term is divided
  by its running mean. After the first quarter
  of the updates, half of the contact examples use one to three of the model's own steps as history, so that the
  contact network sees its own drift.
\end{enumerate}
Checkpoints are selected by a rollout score on validation episodes (for Go2, the last checkpoint of each run is kept; Appendix~\ref{app:architecture}). By default, every 10,000 updates, the model runs rollouts under the recorded actions on up to 1,500 validation episodes. For the ball, pool, and push-T systems, each rollout starts from the first recorded state. The score of these systems is a weighted sum, in meters, of five terms, each with its weight in parentheses: the 95th percentile (p95) of the target-body position error at the target time (weight 1), the p95 of the path root-mean-square (RMS) error (0.5), the p95 of the target-body angle error (5~cm per radian), the fraction of episodes with a wrong count of contact events (5~cm, Sec.~\ref{subsec:protocol}), and the fraction of rollouts that are not finite (1~m). The target body is the body whose error a system reports, such as ball B (the resting ball) in pool, and the target time is the time at which a system is scored, such as 2~s in pool. The path RMS error is the RMS of the target-body position error over the model steps up to the target time. The G1 and pick-and-place scores are sums of error statistics, each divided by a fixed scale. The G1 score uses only rollouts from recorded histories (Sec.~\ref{subsec:protocol}), with terms on the root and joint errors after 1~s, the foot contacts, falls, and non-finite rollouts. The pick-and-place score uses these 1~s rollouts and rollouts from the first state, with terms on the cube pose after 1~s and at 4~s, the arm joints, the contact events, the lift and drop of the cube, and non-finite rollouts. The weights were set by hand. The checkpoint with the best score is kept. The training code of the three-Transformer NRDs never uses test episodes for training or checkpoint selection. Appendix~\ref{app:architecture} states how the checkpoints of the other model variants were selected.

The six systems differ in their states, inputs, and data (Table~\ref{tab:cases}), in their checkpoint scores, and in training details. For example, the policy NRDs of push-T and pick-and-place, in which their policies are trained (Sec.~\ref{subsec:systems}), continue the training of earlier NRDs on larger data sets. The pick-and-place NRDs add a training-only loss in which the collision and contact networks also predict the pose and the slip of the cube relative to the gripper. The Go2 NRD has its own training code and schedule (Sec.~\ref{subsec:go2}).

\subsection{Policy Learning Inside the Frozen NRD}
\label{subsec:policy}

After selection, the network parameters $\theta$ are frozen, and the NRD becomes the environment in which policies are trained.

\emph{State policies with PPO.} The policy $\pi_\phi$ observes a function of the predicted state and the task, and the NRD advances under its action,
\begin{equation}
  \begin{gathered}
  o_t = \eta(\hat s_t, \hat h_t, \tau), \qquad a_t \sim \pi_\phi(o_t),\\
  \hat s_{t+1} = \mathrm{NRD}_\theta(\hat h_t, a_t),
  \end{gathered}
  \label{eq:ppo}
\end{equation}
where $\tau$ is the task, such as a goal or a course, and hats mark predicted quantities. Rewards and episode terminations are also computed from the predicted states. Effects that the NRD does not model, such as terrain features or self-contact, enter as rules on the predicted state. These rules may use geometry, although the learned step does not. Each task has its own action interface, for example joint targets, a task-space motion decoded into joint commands, or a command to a frozen low-level controller. Training uses PPO~\cite{schulman2017proximal} with the update rules of the rsl\_rl library~\cite{schwarke2025rslrl}.

\emph{Camera policies by teacher--student distillation.} A state teacher is trained with PPO in the NRD and observes privileged quantities that the robot's sensors do not provide, such as object poses. A camera student observes images and joint readings. The student is trained inside the NRD by an online variant of DAgger~\cite{ross2011dagger,he2025viral}. Part of the worlds are driven by the student and part by the state teacher, some with action noise. The teacher labels the visited states with its actions, and the student is fitted to these labels. The images come from a batched renderer that is coupled to the NRD only through poses. Batched forward kinematics turns the predicted state of every world into the poses of the links and objects of the scene, and the renderer draws the images of all worlds from these poses on the GPU that runs the NRD. Any batched renderer that draws a scene from poses can therefore serve as the backend, such as the batch ray tracer of Madrona~\cite{rosenzweig2024batch} or the Warp ray tracer of Newton~\cite{nvidiaWarpNewton2025}. The renderer produces images only; the NRD remains the only source of motion.

\emph{Data coverage.} A policy visits states that the data of the NRD may not cover. Two remedies are used. First, episodes of intermediate policies, recorded in the source simulator, are added to the NRD data before the final policies are trained. Second, the policy is kept near the data, for example by ending episodes that leave the range of the data or by fine-tuning from the policy that generated the data (Sec.~\ref{subsec:coverage}).

\emph{Evaluation.} Scores computed inside the NRD guide training, for example the end of a curriculum stage or the choice of a checkpoint. Every policy result that the paper reports as evidence, however, comes from a physics simulator (the source simulator, and for pick-and-place also Chrono) or from a robot. Scores inside the NRD appear only beside such results, to show the gap between the NRD and the simulator.

\section{Study Cases and Evaluation Protocol}
\label{sec:cases}

\subsection{Six Systems}
\label{subsec:systems}

Table~\ref{tab:cases} lists the six systems.

\emph{Bouncing ball.} A ball (radius 0.1~m, mass 1~kg) is launched toward a wall at $x = 5$~m with horizontal speed 4--7~m/s and vertical speed $-10.5$ to $-9$~m/s. The episode ends 0.02~s before the second floor contact.

\emph{Pool.} Ball A is shot without spin at ball B, which is at rest, on a 2.54~m~$\times$~1.27~m table, with shot speeds of 1.5--3.0~m/s and cut angles up to 65$^\circ$. Both balls roll, slide, and spin, hit each other, and hit the cushions during the 2.5~s episode.

\emph{SO101 push-T.} A five-joint SO101 arm with a locked jaw pushes a T-shaped block (bar 100~mm~$\times$~25~mm, stem 25~mm~$\times$~75~mm, 78.75~g) on a table. This is a variant of Push-T~\cite{chi2023diffusionpolicy} based on the pushing tasks of Florence et al.~\cite{florence2021ibc}. A joint proportional-derivative controller tracks a position command that changes every 20~ms. Scripted episodes of 4~s contain linear and rotating pushes, double pushes, near misses, and free motions. Besides NRDs trained on these scripted episodes, push-T has the push-T policy NRD, in which its policies are trained. Its larger data set adds scripted walks and turns of the T and Chrono episodes of PPO policies. In a walk, up to eight short arm moves in 4~s push the T across the table; in a turn, two to four pushes rotate the T in one direction.

\emph{G1 walking.} The HOMIE walking policy~\cite{ben2025homie}, frozen and used as a low-level walking controller, drives the 27-joint Unitree G1 humanoid on a flat floor in MuJoCo. Every 20~ms it maps a velocity command (forward, sideways, turn) and a height command to 12 leg joint targets. The other 15 joint targets, of the waist and the arms, hold a default pose, except in part of the NRD data, where they follow a scripted motion. Task episodes of up to 10~s are complemented by drop and landing probes, in which the robot is released above the ground from a walking state. A footstep policy trained in the G1 NRDs sets the HOMIE command so that the feet land on a course, a row of footprints that may cross planks (Sec.~\ref{subsec:g1}).

\emph{SO101 pick-and-place.} A six-joint SO101 arm picks a 30~mm cube and places it on a plate. In simulation, each task sets a goal position and a goal angle about the vertical axis for the cube. Scripted MuJoCo episodes form the base data, on which the base NRD is trained. They are grasp episodes in seven families (nominal, off-center, one-sided, near-miss, drop, push, and weak closure) and probe episodes in five families (arm motion with the cube out of reach, a thrown cube, a cube sliding on the table, a cube on the fixed jaw, and a cube on the moving jaw). Further data rounds add episodes with command noise, episodes of a scripted expert, and MuJoCo episodes of PPO policies trained earlier in MuJoCo Warp, in a kinematic world, or in an NRD (Sec.~\ref{subsec:pickplace}). The policy NRD of this system, in which its teacher and student policies are trained, is fine-tuned from the base NRD on the base data plus these added episodes.

\emph{Go2 on sand.} A Unitree Go2 policy that follows velocity commands, trained with mjlab~\cite{zakka2026mjlab} on Unitree's flat-ground task~\cite{unitreerlmjlab}, walks on sand modeled with Chrono CRM and on rigid ground in MuJoCo Warp~\cite{mujocowarp2025}. All data come from this policy, called the base policy (Sec.~\ref{subsec:go2}). A lateral hold is a stretch of an episode in which the policy receives a sideways velocity command. The collision and contact networks also receive a ground code of three values for each foot--ground pair: rigid or CRM, cohesion, and friction. The lateral gate set of Table~\ref{tab:cases}, 60 Chrono CRM episodes of sideways walking, is not used for training. Its episodes are part of the acceptance gate, the set of pass rules by which the Go2 NRD was selected among four training seeds.

\begin{table*}[t]
  \centering
  \caption{The six systems. State sizes, in parentheses, count the pose and velocity channels of each moving body. Episode counts are
  training / validation / test where the release gives the split. The test episodes of the ball, pool, push-T, and G1
  systems come from separate collections with new seeds.}
  \label{tab:cases}
  \footnotesize
  \setlength{\tabcolsep}{3pt}
  \begin{tabularx}{\textwidth}{@{}L{1.7cm}L{2.0cm}L{2.3cm}L{2.5cm}L{1.6cm}L{3.6cm}Y@{}}
    \toprule
    System & Source simulator (physics step) & Moving bodies (state) & Contact pairs & Action & Episodes & Policy and judge \\
    \midrule
    Bouncing ball & Chrono (0.125~ms) & Ball (9) & Ball--floor, ball--wall & None & 5,400 / 900 / 1,800 & None; dynamics only \\
    Pool & Chrono (12.5~$\mu$s) & Ball A (9), ball B (9) & A--B, each ball with 4 cushions (9) & None & 19,200 / 2,400 / 4,800 & None; dynamics only \\
    SO101 push-T & Chrono (83.3~$\mu$s) & Arm (10), T (13) & Arm--T & 5 joint position commands & 51,200 / 6,400 / 1,000; policy NRD: 144,112 / 7,828 & PPO in the NRD; Chrono, 912 sealed goals \\
    G1 walking & MuJoCo 3.15 (1~ms) & Robot (67) & Left foot--ground, right foot--ground & 27 joint targets (12 from HOMIE) & 30,685 / 3,413 / 3,608 & PPO footstep policy; MuJoCo, 320 courses \\
    SO101 pick-and-place & MuJoCo 3.15 (0.5~ms) & Arm (12), cube (13) & Fixed jaw--cube, moving jaw--cube, cube--table & 6 joint targets & Base: 37,500 scripted; policy NRD adds 55,994 (noisy, expert, policy); test 3,050 (2,000 grasp, 1,050 probe) & Teacher--student with rendering; real arm, 50 trials \\
    Go2 on sand & Chrono CRM; MuJoCo Warp (rigid) & Robot (37), with a 3-value ground code & Four foot--ground pairs & 12 joint targets & Training pieces (records of up to 10~s): 7.34~h (rigid 2.68~h, CRM 2.68~h, CRM lateral holds 1.99~h); lateral gate set 0.27~h & PPO fine-tuning; Chrono CRM held-out suite; real robot, lateral traverses (tracker) \\
    \bottomrule
  \end{tabularx}
\end{table*}

\subsection{Evaluation Levels and Statistics}
\label{subsec:protocol}

The evaluation has three levels, from the NRD alone to the physical robot.
\begin{enumerate}
  \item \emph{Dynamics.} The NRD runs open-loop rollouts on test episodes: it advances its own predicted states under the recorded actions. For Go2, the share of stalled 4~s windows in Sec.~\ref{subsec:legged-dynamics} comes instead from rollouts in which the base policy acts in closed loop inside the NRD. For the ball, pool, and push-T systems, a rollout starts
  from the first recorded state and runs to the target time. For G1 and pick-and-place, a
  rollout starts from the recorded four-state history at a window start (windows start every 0.5~s) and runs for 1~s. Whole-episode
  rollouts are also reported. A contact event is the start of a contact of one pair. An episode has its events right
  when, for every pair, the model starts as many contact events as the record has.
  \item \emph{Policies in the source simulator.} The trained policy runs closed loop in the source simulator, with
  the same interface as during its training in the NRD. Each task has its own fixed success rule (Sec.~\ref{sec:policies}).
  \item \emph{Hardware.} The policy runs on the physical robot without further training (Sec.~\ref{sec:hardware}).
\end{enumerate}
We report 95\% Wilson score intervals~\cite{wilson1927} for the pooled push-T result (Table~\ref{tab:pusht}) and the robot placement proportions (Table~\ref{tab:pickplace}) under a binomial model for the tested task mix. The G1 footstep policy and a tuned hand-written baseline (H-FS) run on the same courses and are compared with the two-sided exact conditional McNemar test~\cite{mcnemar1947,fagerland2013mcnemar}. This test looks only at the courses that one of the two completes and the other fails.

\emph{Test sets and selection.} No test episode was used for training. Some tests, however, also guided development or selection. For each policy test, the result sections state how the test was fixed and run and whether it played such a role. During development, earlier designs of the contact-aware NRD were compared on the dynamics test episodes of the ball, pool, push-T, and G1 systems. The pick-and-place NRD test (3,050 episodes) was run once on the two released NRDs, the base NRD and the policy NRD, and had been run once before on an earlier NRD design.

\section{Dynamics on Test Episodes}
\label{sec:dynamics}

This section reports the open-loop errors of the released NRDs with three Transformer networks (3T) on the test episodes, as medians unless noted. The column of this model in Table~\ref{tab:architecture} also gives p95 errors. For push-T, that column describes the push-T policy NRD. The ball, pool, and G1 systems each have two NRDs trained with different seeds, and push-T has two scripted-push NRDs, trained with different seeds on scripted pushes only. A range gives the values of the two NRDs.

\subsection{Impacts: Bouncing Ball and Pool}
\label{subsec:impacts}

Both bouncing-ball NRDs place the ball within 0.90~mm (median) of its Chrono position at 1.7~s, after one floor bounce and one wall impact. In the rollouts of both NRDs, all 1,800 test shots have the recorded floor and wall contacts and no extra contact event. This check compares event counts, not event times. In the pool system, the two NRDs place ball B at 2~s within 0.64--0.69~mm (median) of Chrono, and 4,783--4,787 of the 4,800 shots have the recorded number of contact events in each of the nine contact pairs.

\subsection{Pushing: SO101 Push-T}
\label{subsec:push-dynamics}

After 4~s of open-loop rollout, the two scripted-push NRDs predict the final T position within 0.37--0.43~mm and its angle within 0.20--0.23$^\circ$ at the median. In 181 of the 1,000 test episodes the T stays still, that is, it moves less than 5~mm and turns less than 0.05~rad. These are near misses, free motions, and one short push. In five of them the arm touches the T, so 824 episodes have an arm--T contact (Fig.~\ref{fig:architecture}(c)). On the 819 episodes in which the T moves, the median T position error at 4~s is 0.51--0.56~mm. The event count matches the record in 697--708 of the test episodes. The largest T position error (44--55~mm) occurs in a near miss in which the model starts a contact that does not occur.

The push-T policy NRD has the same design but was trained on 144,112 episodes, which add scripted walks and turns of the T and Chrono episodes of PPO policies to the scripted pushes. On the scripted-push test episodes, its T position error at 4~s is 0.44~mm at the median and 2.35~mm at the p95 (Table~\ref{tab:architecture}), against 0.37--0.43~mm and 2.70--3.07~mm for the two scripted-push NRDs. These test episodes were used to monitor the push-T policy NRD during its development.

\subsection{Legged Contact and Grasping}
\label{subsec:legged-dynamics}

\emph{G1 walking.} The G1 test set has 2,000 task episodes of up to 10~s and 1,608 probes (1,310 drop and 298 landing probes). The task episodes form two task families: 1,250 nominal episodes, with random schedules of commands to stand, start, walk, turn, squat, and stop, and 750 difficult episodes, with abrupt command changes, noise on the applied leg targets, perturbed start states, and a moving upper body. On the 2,000 task episodes, rollouts of 1~s from recorded histories keep the root within 6.9--7.2~mm of MuJoCo at the median and within 59.8--60.8~mm at the p95. The foot-contact switches produce 0.097--0.100 wrong events per recorded event, where a wrong event is a missed or false start or end of a foot contact. At the p95, a matched event lies within 20~ms, one model step, of its recorded time. Over a whole task episode, the root drifts by 92--93~mm (median over the 2,000 task episodes, at the end of each episode). The 3T column of Table~\ref{tab:architecture} gives one of these two NRDs on other episode sets: all 3,608 test episodes for the 1~s windows (p95 61.8~mm), and the 1,929 task episodes that last the full 10~s for the error after 10~s (median 90.5~mm). The whole-episode rollouts predict no false fall among 3,608 test episodes, but the two NRDs find only 12 and 23 of the 36 recorded falls, all of which occur in drop probes.

\emph{Pick-and-place.} The base NRD was trained on scripted episodes. The policy NRD was fine-tuned from the base NRD, with added noisy-command, expert, and PPO-policy episodes, for coverage of the states that policies visit (Sec.~\ref{subsec:pickplace}). On 2,000 scripted test episodes in seven grasp families, the base NRD keeps the cube within 0.16~mm and the policy NRD within 0.22~mm in rollouts over 1~s windows (median; p95 3.48 and 4.13~mm). Over whole 4~s rollouts, the two NRDs keep the cube within 1.20 and 1.37~mm. The policy NRD thus gives up a little accuracy on scripted grasps. The test contains only scripted families, so it does not measure the coverage that the fine-tuning added.

\emph{Go2 on sand.} The Go2 check asks whether the NRD reproduces the stall of the base policy when it walks sideways on sand in Chrono CRM (Sec.~\ref{subsec:go2}). The acceptance gate of the NRD (Sec.~\ref{subsec:systems}) includes 60 lateral (sideways-walking) Chrono CRM episodes of the base policy. These episodes were not used for training, but they were used to select the NRD. A settled lateral window is a 4~s window in which the command asks mainly for sideways walking and holds steady. Its mean commanded lateral speed is at least 0.3~m/s and no less than its mean commanded forward speed. Each part of the command (forward speed, lateral speed, and turn rate) stays within 0.1~m/s of its window mean (0.1~rad/s for the turn rate), from 1~s before the window to its end. Such a window is stalled when the mean lateral speed of the robot base in the commanded direction is less than 20\% of the commanded lateral speed. The check uses 262 settled lateral 4~s windows from 30 of the 60 episodes, with the base policy in closed loop inside the NRD and the recorded target noise and swing lift replayed. The NRD predicts a stall in 33.2\% of these windows, against 54.2\% in Chrono. The NRD thus reproduces the stall, but less often than Chrono.

\section{Effect of the Three-Network Split}
\label{sec:architecture}

This section compares four variants of the NRD on each system. The 3T is the released design, with three Transformer networks. The other three variants have three networks with MLP trunks (3M), one Transformer network (1T), or one MLP network (1M).

\subsection{Variants and Matching}
\label{subsec:arch-variants}

In the 3M, a two-block residual MLP of width 256 over the flattened tokens replaces each Transformer encoder, and the step rule is unchanged. The 1T and the 1M are one-network models. Each predicts the velocity change of all bodies with a single network, and poses follow from \eqref{eq:integrate}. They have no collision and no contact network, so they predict no contact switch, and the recorded contact labels serve only to select their training windows. They read one token per history step. The token holds the states of all moving bodies and, in the robot systems, the command of that step, whereas the three-network models read only the current command. The 1T is a causal Transformer with six layers and eight heads, and the 1M is a residual MLP over the same tokens. Every variant is trained on the data of the 3T of its system, with the same history and model step. In pick-and-place, these data include episodes of two PPO policies trained in an earlier 3T NRD (Sec.~\ref{subsec:pickplace}). Within each system, the four architectures were matched to within 3\% of the trainable parameter count of the 3T (2.40--2.53~M). Every other variant was within 1\% of that count, except the pick-and-place 1T (2.6\%).

In the ball, pool, push-T, and G1 systems, the 3M, 1T, and 1M are trained for 150,000 updates, the length of one 3T run. The 3M is trained in the two network-training stages of the 3T, and the one-network models in one stage. The push-T 3T is the push-T policy NRD. It came not from one run but from warm-started runs while its data set grew (Table~\ref{tab:compute}). In pick-and-place, the 3M, 1T, and 1M are trained like the 3T: for 150,000 updates from random weights on the base data, and then fine-tuned for 20,000 updates on the data of the policy NRD. In Go2, each NRD of every variant is trained from random weights for 13,500 updates, like the 3T (Sec.~\ref{subsec:go2}). The 3T and the 3M are trained with the objective of Sec.~\ref{subsec:training}. The one-network models of the pick-and-place and Go2 systems are trained with the same objective, with the one network in the place of the core and contact networks. The one-network models of the ball, pool, push-T, and G1 systems are trained with a \emph{single loss}, the sum of a one-step loss over all steps and a rollout loss (Appendix~\ref{app:architecture}).

\emph{What is compared.} The comparison is between complete training recipes. Besides the number of networks, the recipes differ in the inputs, in contact supervision (the one-network models of Tables~\ref{tab:architecture} and~\ref{tab:architecture-policies} receive no contact label as a target), in the loss, and in checkpoint selection. In the ball, pool, and G1 systems, the 3T has two training seeds (Sec.~\ref{sec:dynamics}), and the push-T 3T is one model. Each Go2 variant has four seeds, and the other variants have one. All variants of a system are scored on the same episodes with the same error definitions (Table~\ref{tab:architecture}), and the variants were compared on these test episodes during the study.

\begin{table*}[t]
  \centering
  \caption{Architecture study: open-loop errors on the test episodes of each system (Go2: validation windows), median
  / p95 unless noted. 3T and 3M: three networks with Transformer or MLP trunks; 1T and 1M: one Transformer or one MLP
  network. The 3T is one of the two NRDs of Sec.~\ref{sec:dynamics} (push-T: note c; pick-and-place: the policy NRD; Go2: note d). A cube is held when it is in
  both jaws and off the table at the window start. Bold marks the lowest errors and the pre-impact drift percentages closest to 50\%.}
  \label{tab:architecture}
  \footnotesize
  \setlength{\tabcolsep}{5pt}
  \begin{tabularx}{\textwidth}{@{}>{\raggedright\arraybackslash\hangindent=2em\hangafter=1}Xcccc@{}}
    \toprule
    System (episodes) and quantity & 3T & 3M & 1T & 1M \\
    \midrule
    Bouncing ball (1,800 shots): position at 1.7~s (mm) & \textbf{0.90 / 2.09} & 1.77 / 4.46 & 7.37 / 18.12 & 8.83 / 23.20$^{a}$ \\
    \midrule
    Pool (4,800 shots): ball B position at 2~s (mm) & \textbf{0.69 / 2.41} & 1.20 / 4.15 & 3.11 / 9.44 & 5.37 / 15.40$^{a}$ \\
    \hspace*{1em}ball B at rest, 0.20~s, before the earliest contact: position, median (mm) & \textbf{0.0004} & \textbf{0.0004} & 0.05 & 0.39$^{a}$ \\
    \hspace*{1em}shots with ball B shifted, at 0.20~s, to the side to which the coming impact will push it (\%) & \textbf{50}$^{b}$ & \textbf{50}$^{b}$ & 84 & 83$^{a}$ \\
    \midrule
    Push-T (1,000 scripted episodes): T position at 4~s (mm) & \textbf{0.44 / 2.35}$^{c}$ & 4.68 / 42.62 & 1.09 / 3.04 & 1.06 / 3.08$^{a}$ \\
    \hspace*{1em}T at rest, 0.72~s, before the earliest contact: position, median (mm) & \textbf{0.0013} & 0.0023 & 0.07 & 0.30$^{a}$ \\
    \midrule
    G1 walking (all 3,608 test episodes): root position, 1~s windows, p95 (mm) & 61.8 & 101.1 & \textbf{38.7} & 47.8$^{a}$ \\
    \hspace*{1em}whole-episode rollouts (1,929 full-length task episodes): root position after 10~s, median (mm) & 90.5 & 243.0 & \textbf{60.2} & 72.3$^{a}$ \\
    \midrule
    Pick-and-place (2,000 scripted episodes): cube position, 1~s windows (mm) & \textbf{0.22 / 4.13} & 0.65 / 13.69 & 0.31 / 6.35$^{a}$ & 0.41 / 10.50$^{a}$ \\
    \hspace*{1em}cube held at the window start (6,315 windows): cube angle after 1~s, p95 (deg) & \textbf{3.2} & 4.8 & 16.1$^{a}$ & 20.2$^{a}$ \\
    \hspace*{1em}same windows: cube position after 1~s, p95 (mm) & \textbf{5.0} & 19.2 & 8.8$^{a}$ & 13.1$^{a}$ \\
    \midrule
    Go2 on sand (245 validation windows): base position after 0.2~s, median (mm)$^{d}$ & 4.8 & 4.7 & 4.2 & \textbf{4.1} \\
    \hspace*{1em}base position after 2~s, median (mm)$^{d}$ & 89.9 & \textbf{85.6} & 134.8 & 125.1 \\
    \bottomrule
    \multicolumn{5}{@{}p{0.98\textwidth}@{}}{$^{a}$With a ridge-fitted linear path as in the 3T core network. In
    the ball, pool, push-T, and G1 models this path is fitted on all training steps, not only on contact-free steps,
    and in pool and push-T it is one map for both bodies, so its ball-B output also reads ball A and its T output
    also reads the arm. $^{b}$Drift of one sign in all shots (Sec.~\ref{subsec:arch-rest}). $^{c}$The push-T 3T is the push-T policy NRD (Secs.~\ref{subsec:push-dynamics}
    and~\ref{subsec:pusht}). $^{d}$Windows of lateral holds; horizontal position; mean of four training seeds.}
  \end{tabularx}
\end{table*}

\begin{figure*}[t]
  \centering
  \includegraphics[width=\textwidth]{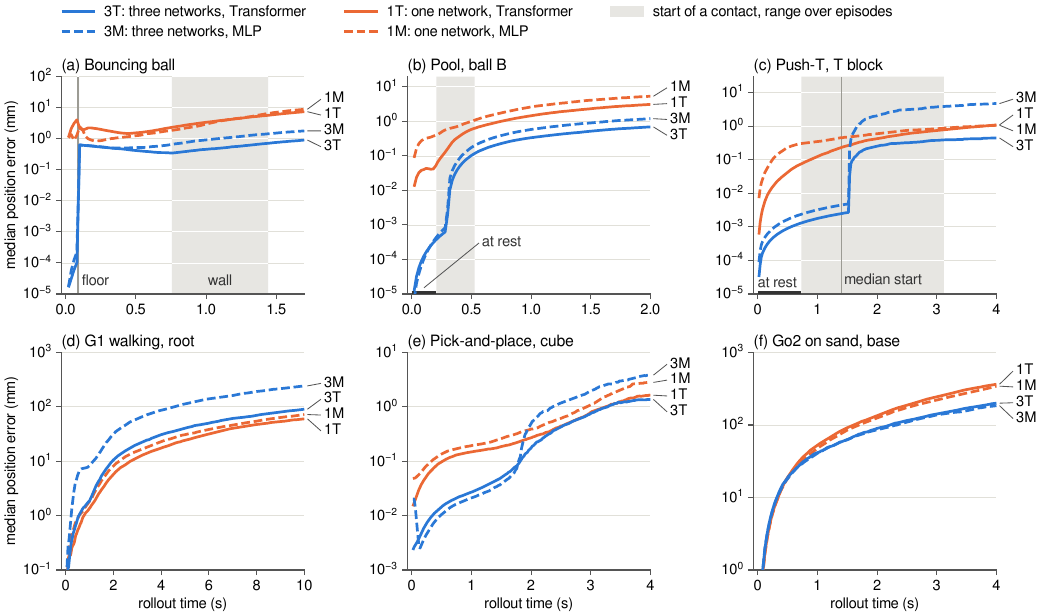}
  \caption{Median open-loop position error against rollout time for the models of Table~\ref{tab:architecture}
  (logarithmic axis). Gray bands: range, over the episodes, of the time at which a contact starts. Bar on the time axis in (b) and
  (c): time before the earliest contact of the test set, in which the body is at rest. (a) Ball; hairline: floor
  contact (0.082--0.095~s); band: wall contact (0.76--1.44~s). (b) Pool, ball B; band: first contact. (c) Push-T, T
  block; band: first contact; hairline: its median start in the 824 of 1,000 episodes with an arm--T contact. The 3T
  and 3M errors step at 1.54~s, when half of all episodes have had the contact. (d) G1, root, the 1,929 of the 2,000
  task episodes that last the full 10~s, rollouts from the first state. (e) Pick-and-place, cube, whole 4~s rollouts
  from the first state, in which the cube first rests on the table. (f) Go2 on sand, robot base, 245 validation
  windows of lateral holds, mean of four training seeds; rollouts that diverge stay in the medians.}
  \label{fig:architecture}
\end{figure*}

\subsection{A Body at Rest Waits for Contact}
\label{subsec:arch-rest}

In the pool system, ball B rests until ball A reaches it. At 0.20~s, the last model step before the earliest contact of the test set, the median position error of ball B is 0.0004~mm for the 3T and for the 3M, against 0.05~mm for the 1T and 0.39~mm for the 1M (Table~\ref{tab:architecture}). At that step, the one-network models have shifted ball B to the side to which the coming impact will push it in 84\% (1T) and 83\% (1M) of the 4,800 shots. For the three-network models, the share is 50\%, the share of a drift that ignores the shot. Their drift has the same sign in all shots, and the coming impact pushes ball B to each side in 2,400 of the 4,800 shots. The sideways shift of ball B by the one-network models has a median of 0.04~mm for the 1T and 0.18~mm for the 1M. The T block of push-T, which rests until the arm reaches it, shows the same difference between three networks and one (Table~\ref{tab:architecture}).

The one-network models read all bodies at once, and they react to the approaching ball before any contact. In pool and push-T, the error curves of the one-network and three-network models separate before the first contact (Fig.~\ref{fig:architecture}(b),(c)).

\subsection{Impacts and Pushes}
\label{subsec:arch-impacts}

On the test episodes, the 3T has the lowest median and p95 errors in the three systems where contacts are discrete events (ball, pool, and push-T), and the 3M follows it on the ball and in pool (Table~\ref{tab:architecture}, Fig.~\ref{fig:architecture}(a)--(c)). On the scripted test pushes of push-T, the one-network models have 2.4 to 2.5 times the median error of the 3T and 1.3 times its p95 error. The push-T validation episodes, however, which also hold walks and turns of the T and policy episodes, give a different result. On them, the 3T keeps the lowest median error, but the two one-network models have lower p95 errors than the 3T (Appendix~\ref{app:architecture}). For push-T, the p95 advantage of the 3T therefore holds on the scripted test pushes only.

\subsection{A Grasped Cube and the Policies Trained on It}
\label{subsec:arch-grasp}

\emph{Open loop.} The three-network models keep the angle of a grasped cube. In the pick-and-place windows of 1~s that start with the cube held, the p95 error of the cube angle after 1~s is 3.2$^\circ$ (3T) and 4.8$^\circ$ (3M), against 16.1$^\circ$ (1T) and 20.2$^\circ$ (1M). In the same windows, the p95 error of the cube position does not separate one network from three (Table~\ref{tab:architecture}).

\emph{Policies.} In two systems, pick-and-place and Go2, policies were trained in an NRD of each variant (Table~\ref{tab:architecture-policies}, and Sec.~\ref{subsec:arch-legged} for Go2). The policy pipelines are those of Secs.~\ref{subsec:pickplace} and~\ref{subsec:go2}. They were built with 3T NRDs and were applied to the other three variants. For pick-and-place, the comparison uses the first PPO teacher, a state policy that is the first stage of the teacher--student chain of Sec.~\ref{subsec:pickplace}, trained with the same PPO budget for every variant. The comparison stops at this state teacher: no camera student was trained in a 3M, 1T, or 1M NRD. The 3T row uses the policy NRD, in which the camera student tested on the real arm (Sec.~\ref{subsec:pickplace}) was also trained.

\begin{table}[t]
  \centering
  \caption{Architecture study: policies trained in the NRD of each variant. Pick-and-place: number of the 256 development
  tasks solved by the first PPO teacher (cube within 15~mm of its goal position and 15$^\circ$ of its goal angle about the vertical axis) in each of three PPO
  runs, evaluated in the NRD in which it was trained (own NRD), in MuJoCo, and in a Chrono model of the scene. Go2 on sand: stuck-time ratio (stuck time divided by that of the base policy) in the Chrono
  CRM selection suite, mean [range] of three PPO runs (Sec.~\ref{subsec:arch-legged}). Real robot: one policy per
  variant, from its first PPO run, at a lateral command of 0.5~m/s; times to cross the 20--140~cm band of the lateral
  displacement in the five scored traverses of the track, three toward $+y$ (the left of the robot) and two toward $-y$, each
  group in the order in which the robot walked them (Sec.~\ref{subsec:go2}). Bold marks the highest task counts per run, the lowest mean stuck-time ratio, and the shortest median crossing time in each direction.}
  \label{tab:architecture-policies}
  \footnotesize
  \setlength{\tabcolsep}{3pt}
  \begin{tabularx}{\columnwidth}{@{}l>{\centering\arraybackslash}X>{\centering\arraybackslash}X>{\centering\arraybackslash}X@{}}
    \toprule
    \multicolumn{4}{@{}l}{\emph{SO101 pick-and-place, first PPO teacher, tasks solved}} \\
    Variant & Own NRD & MuJoCo & Chrono \\
    \midrule
    3T & \textbf{248, 249, 248} & \textbf{252, 253, 251} & \textbf{252, 252, 250} \\
    3M & 7, 0, 1 & 5, 0, 0 & 4, 0, 0 \\
    1T & 0, 240, 228 & 0, 16, 28 & 0, 19, 29 \\
    1M & 97, 141, 159 & 15, 23, 29 & 17, 23, 30 \\
    \bottomrule
  \end{tabularx}

  \vspace{4pt}
  \begin{tabular*}{\columnwidth}{@{\extracolsep{\fill}}lccc@{}}
    \toprule
    \multicolumn{4}{@{}l}{\emph{Go2 on sand}} \\
     & Chrono CRM & \multicolumn{2}{c}{Real robot, 20--140~cm (s)} \\
    \cmidrule(lr){2-2}\cmidrule(l){3-4}
    Variant & Stuck-time ratio & Toward $+y$ & Toward $-y$ \\
    \midrule
    3T & \textbf{0.25} [0.22--0.28] & \textbf{2.8, 3.6, 2.7} & 2.6, 2.6 \\
    3M & 0.28 [0.27--0.30] & 3.0, 2.8, 3.9 & 2.7, 2.5 \\
    1T & 0.40 [0.35--0.48] & 5.0, 3.8, 4.6 & 2.8, 2.4 \\
    1M & 0.27 [0.24--0.31] & 5.3, 5.0, 4.7 & \textbf{2.4, 2.4} \\
    Base & 1 & 6.8, 6.6, 6.1 & 7.2, 5.8 \\
    \bottomrule
  \end{tabular*}
\end{table}

The teachers from the 3T NRD solved 251--253 of the 256 development tasks in MuJoCo. The teachers from the 3M NRD solved at most 5: within the training budget, PPO did not learn to carry the cube in that NRD. In that NRD, a grasped cube shifts by about 6~mm in the 0.2~s after the arm starts to move, against about 1~mm in the 3T NRD. With a policy pipeline built for the 3T, three networks alone were therefore not sufficient. The trunk mattered here. The teachers from the one-network NRDs solved 0 to 29 tasks in MuJoCo, although two of the three 1T teachers solved 240 and 228 tasks in their own NRD; the third never lifted the cube. On a second computer, in the same MuJoCo evaluation of the twelve teachers (four variants, three PPO runs each), the 3T and 3M teachers solved the same tasks as in Table~\ref{tab:architecture-policies}, and three of the six one-network teachers solved one to three tasks more (at most 31).

The turn of the cube in the gripper offers an explanation for the failures in MuJoCo of the teachers from the one-network NRDs. In these NRDs, the angle of a grasped cube is not locked to the gripper. In carry windows of the validation episodes, the windows in which the gripper carries the cube, the cube turns in the gripper by 28.5--33.1$^\circ$ at the p95 over 1~s, against 3.5--5.5$^\circ$ in the three-network NRDs. These windows are a different set from the held-cube test windows of the open-loop comparison above. In MuJoCo, where the cube follows the gripper, five of the six one-network teachers lift the cube, and they leave it 26--35$^\circ$ from its goal angle (median per teacher), outside the 15$^\circ$ tolerance of the success rule.

A Chrono model of the scene, which uses another contact solver with the parameter values of the MuJoCo model, gives the same result for all four variants (Table~\ref{tab:architecture-policies}). In Chrono, each of the twelve teachers solved within three tasks of its MuJoCo count, and a scripted expert solved 255 tasks in both simulators.

\subsection{Legged Contact}
\label{subsec:arch-legged}

\emph{G1 walking.} On all 3,608 test episodes (Sec.~\ref{subsec:legged-dynamics} uses the 2,000 task episodes), the p95 root error after 1~s is 61.8~mm for the 3T against 38.7~mm for the 1T. In whole-episode rollouts (Fig.~\ref{fig:architecture}(d)), the median root error of the 1T is below that of the 3T at every horizon from 0.2~s on. After 2, 5, and 10~s, it is 0.55, 0.59, and 0.67 times the median 3T error. By these two measures, a single Transformer of the same size has the lower open-loop error for walking on a flat floor.

\emph{Go2 on sand.} With each value the mean of four training seeds, the order of the variants depends on the rollout horizon. The errors are those of the base position of the robot in lateral holds. The one-network models have the smaller median error after 0.2~s of rollout (4.1--4.2 against 4.7--4.8~mm for the three-network models) and the larger one after 2~s (125--135 against 86--90~mm, Fig.~\ref{fig:architecture}(f)). The share of stalled 4~s windows in the lateral gate episodes (Sec.~\ref{subsec:legged-dynamics}) does not separate the four variants (25--29\%, against 54.2\% in Chrono).

\emph{Go2 policies.} For each variant, three PPO fine-tuning runs (Sec.~\ref{subsec:go2}) were made in the one of its four NRDs with the smallest gap to Chrono in the share of stalled 4~s windows (Sec.~\ref{subsec:legged-dynamics}). This gap was measured on the 245 validation windows of Table~\ref{tab:architecture}, with the base policy in closed loop inside the NRD. The PPO rewards of Go2 read the foot-contact switch of the collision network, and so does the support rule of the G1 footstep task (Sec.~\ref{subsec:g1}). A one-network NRD has no such switch. In the Go2 1T and 1M NRDs, the foot-contact flags of the rewards come instead from a fixed rule on the predicted foot height and vertical speed. On the lateral-hold validation windows, these flags have an agreement of 0.86 with the recorded contacts, against 0.96 for the collision network of the 3T and 3M. Table~\ref{tab:architecture-policies} scores each policy on a Chrono CRM selection suite. This suite was used during the study to compare runs, and it is separate from the held-out suite of Sec.~\ref{subsec:go2}. It has 48 episodes per policy (three terrains, eight commands, two repeats), with different terrain parameters and command schedules. Six commands contribute to stuck time (four lateral holds, a reversal, and a diagonal). We count the union of 1~s windows in which mean speed along the command is below 40\% of the commanded speed. This score differs from the share of stalled 4~s windows used to choose the NRD. In the selection suite, the rest of a hold counts as stuck after a fall but not after an exit from the sand bed. Only the 1T has a range of stuck-time ratios that does not overlap that of the 3T. On rigid ground in MuJoCo, none of the twelve fine-tuned policies fell.

On a real Go2 on sand, one policy of each variant, from the first of its three PPO runs, walked sideways along a leveled track, back and forth, at a constant lateral command of 0.5~m/s (Sec.~\ref{subsec:go2}). Five crossings of a 1.2~m band along the track, with the four reversals of direction between them, took the 3M and the 3T 21~s each, the 1M and the 1T 28~s each, and the base policy 49~s. The two policies from the three-network NRDs thus had the shortest total time, and all four policies were faster than the base policy in every crossing (Table~\ref{tab:architecture-policies}, Fig.~\ref{fig:go2-real}).

\subsection{MLP or Transformer Trunks}
\label{subsec:arch-trunk}

With three networks, MLP trunks come close to Transformer trunks only on Go2, where their median error after 2~s is 0.95 times the median 3T error. In the other five systems, the 3M is less accurate than the 3T (Table~\ref{tab:architecture}). In pick-and-place, the median cube position error of the three-network MLP model after 4~s is 2.8 times that of the 3T (Fig.~\ref{fig:architecture}(e)).

\section{Policies in the Source Simulator}
\label{sec:policies}

\subsection{SO101 Push-T in Chrono}
\label{subsec:pusht}

\emph{Outcome.} A policy trained only in the push-T policy NRD was scored in the sealed Chrono test: a test that was run once, under a test rule fixed before the test, from start states that neither training nor selection used. In this test, the policy reached 694 of 784 goals of the five goal types on which it was trained (Table~\ref{tab:pusht}). It also reached 46 of 128 goals of a combined type that no curriculum stage contained: a translation of 40--80~mm and a rotation of $\pm$20--45$^\circ$ at once, in 8~s.

\emph{Task and training.} The policy must push the T to a goal pose $(x, y, \psi)$. Every 0.1~s it chooses a planar displacement of the finger and a change of the gripper yaw. An inverse-kinematics decoder turns this choice into joint commands every 20~ms. A curriculum of 13 stages (400 updates in total) introduces small and large translations and rotations and tightens the position tolerance from 25~mm to 10~mm. A continuation of 250 updates follows: it repeats the last stage for 150 updates and then draws one goal of each type on all 2,048 training start states. Scores of the policy inside the NRD, computed every 25 updates on validation goals, decide when a curriculum stage ends.

\emph{Selection and test.} This policy was chosen from three candidate policies by a rule fixed before the test. The rule uses their success in Chrono on validation goals that were fixed before training. A goal counts as reached when, at the end of the task time of its goal type, the T lies within 10~mm and 3$^\circ$ of the goal, has been at rest for 0.1~s, and no invalid event has occurred. The invalid events are the arm touching the table, a link other than the finger touching the T, the T lifted or tilted, and the T too close to the robot base.

\begin{table}[t]
  \centering
  \caption{SO101 push-T: goals reached by the selected policy in the sealed Chrono test, for each of the five goal types on which it was trained
  (deterministic policy; Wilson 95\% interval for the total).}
  \label{tab:pusht}
  \footnotesize
  \setlength{\tabcolsep}{3pt}
  \begin{tabularx}{\columnwidth}{@{}YL{2.6cm}c@{}}
    \toprule
    Goal type & Goal (task time) & Reached \\
    \midrule
    Small translation & 10--30~mm (6~s) & 184/192 \\
    Large translation 1 & 40--60~mm (6~s) & 165/192 \\
    Large translation 2 & 60--100~mm (8~s) & 107/128 \\
    Small rotation & $\pm$10--25$^\circ$ (6~s) & 120/128 \\
    Large rotation & $\pm$50$^\circ$ in place (6~s) & 118/144 \\
    \midrule
    Total & & 694/784 \\
     & & 86.1--90.6\% \\
    \bottomrule
  \end{tabularx}
\end{table}

\emph{Results.} Over the five goal types on which it was trained, the selected policy reaches 88.5\% of the goals, from 82\% for large rotations in place to 96\% for small translations (Table~\ref{tab:pusht}). Its median final errors per goal type are 3.0--5.4~mm in position and 0.6--1.2$^\circ$ in angle. Chrono entered policy training only through the NRD's training data and the start states recorded in Chrono.

\subsection{G1 Footsteps in MuJoCo}
\label{subsec:g1}

\emph{Outcome.} A footstep policy trained only in the two G1 NRDs sets the velocity command of the frozen HOMIE walking controller. The task is to walk a course, a row of footprints on which the feet must land in order. Some courses cross planks separated by gaps. In MuJoCo, it completed 98.1\% of 320 final-test courses (here and below, the mean of two PPO seeds), against 7.5\% for H-FS (hand-written footsteps), a tuned heuristic that sets the command of the same controller (Table~\ref{tab:g1}). The G1 NRDs saw only a flat floor: planks entered policy training as a support rule on the predicted foot positions, described below.

\emph{Task and training.} Every 20~ms the policy sets the HOMIE command so that the feet land on a given row of footprints. It observes 163 values: the body state in the pelvis heading frame; the offset and heading error against the course line; the next four footprints, with their foot (left or right), step length and width, and free plank length and width; and timing and placement status. Planks exist only in the policy's observation and in a support rule: an episode in the NRD ends when, in two consecutive states, a foot in contact has a sole point outside every plank, with each plank shrunk by a 2~cm margin. Further rules stand in for effects that the NRD does not model. The NRD has no self-contact, so the legs may not come closer to each other than 4~mm, a limit checked on their swept volumes. No joint may leave the range of the NRD training data by more than 0.05~rad. Each episode runs in one of the two G1 NRDs (Sec.~\ref{subsec:legged-dynamics}), drawn at random. A curriculum of six stages moves from straight flat courses to plank courses with gaps of up to 13~cm and to stops before a platform edge. A stage ends when validation rules computed in the NRD hold, or when it reaches its update limit.

\emph{Evaluation.} The policy and H-FS run on the same final-test courses in MuJoCo, 64 in each of five course families (Table~\ref{tab:g1}). The two flat families are F1, with changing step length, and F2, with curves, lane changes, and step lengths up to 0.34~m. The two plank families mix gaps of 3--13~cm and one to three footprints on each of eight planks. The planks are 2~m wide across the path in MP (mixed planks) and 0.5~m wide in MN (mixed narrow planks). The edge-stop family (ES) ends 2--4~cm before the edge of the last platform. The seeds of the final-test courses were fixed before training, and the final test was run once, after the policy was frozen. The choices made during the study were guided by 64 development courses per family, generated with other seeds. On each course, the robot stands for 1~s, and the footstep policy or H-FS then has 12~s to complete the course. A course is completed when the robot steps on every footprint in order with the correct foot, with no step more than 15~cm off, and, on a stop course, then stands still for 0.5~s. A wrong foot, a step more than 15~cm off, more than three corrective steps, 1.5~s without a new footprint, an unsettled stop, or a fall ends the course as a failure. A completion is clean if it also has no touchdown over a gap and no contact with a sole point off the planks. H-FS turns the next footprints into a velocity command. Its four parameters were tuned over 36 settings on separate courses.

\begin{table}[t]
  \centering
  \caption{G1 footsteps in MuJoCo, 64 final-test courses per course family. Values: policy (mean of two PPO seeds) / H-FS.
  McNemar $p \le 7.2\times 10^{-15}$ for each seed against H-FS in every family (completion, paired on courses).
  Within 5~cm: of the footprints that the robot stepped on, the share hit within 5~cm. Bold marks the higher percentages and lower fall counts in each pair, including ties.}
  \label{tab:g1}
  \footnotesize
  \setlength{\tabcolsep}{3pt}
  \begin{tabular*}{\columnwidth}{@{\extracolsep{\fill}}lcccc@{}}
    \toprule
    Family & Completion (\%) & Clean (\%) & Within 5~cm (\%) & Falls \\
    \midrule
    F1 & \textbf{99.2} / 23.4 & \textbf{99.2} / 23.4 & \textbf{99.9} / 41.0 & \textbf{0} / \textbf{0} \\
    F2 & \textbf{95.3} / 14.1 & \textbf{95.3} / 14.1 & \textbf{98.9} / 43.4 & \textbf{0} / \textbf{0} \\
    MP & \textbf{97.7} / 0.0 & \textbf{89.8} / 0.0 & \textbf{99.3} / 25.8 & \textbf{0} / 29 \\
    MN & \textbf{99.2} / 0.0 & \textbf{93.0} / 0.0 & \textbf{99.2} / 24.7 & \textbf{0} / 26 \\
    ES & \textbf{99.2} / 0.0 & \textbf{94.5} / 0.0 & \textbf{99.4} / 19.4 & \textbf{0} / 33 \\
    \midrule
    All 320 & \textbf{98.1} / 7.5 & \textbf{94.4} / 7.5 & -- & \textbf{0} / 88 \\
    \bottomrule
  \end{tabular*}
\end{table}

\emph{Results.} H-FS completes no course that the policy fails. In the two flat families, H-FS fails mostly by stepping with the wrong foot (30 and 32 of 64 courses). The policy's footprint error is 1.3--2.0~cm at the median and 3.0--3.9~cm at the p95.

\section{Policies on Hardware}
\label{sec:hardware}

\subsection{SO101 Pick-and-Place with a Camera Policy}
\label{subsec:pickplace}

\emph{Outcome.} A camera student was trained only in the NRD, on images ray-traced from the poses that the NRD predicts. No image of the real robot or scene was among its training samples. On a real SO101 arm, the student placed the cube in 36 of 50 stress-test episodes over six sessions (72\%, Wilson interval 58--83\%; Table~\ref{tab:pickplace}). The student was selected in a screening trial of candidate students on the real arm (see \emph{Selection} below).

\emph{Training chain.} The base NRD of the arm and cube was trained on 37,500 scripted MuJoCo episodes in 12 families (seven grasp and five probe families, Sec.~\ref{subsec:systems}). The policy NRD was fine-tuned from the base NRD so that it covers the states that policies visit. Its fine-tuning data are the 37,500 base episodes plus 10,000 episodes with policy-like command noise, 26,763 episodes of a scripted expert, and 19,231 MuJoCo episodes of seven PPO policies trained earlier in the study. Two of these policies were trained in MuJoCo Warp, three in a rule-based kinematic world without contact dynamics, and two in an earlier 3T NRD of this system. Every teacher and student was trained only in this policy NRD. A first PPO teacher acted through a scripted action decoder, which turns the choices of the teacher (gripper motions and when to start scripted grasp and release motions) into joint targets and reads the true cube pose. This teacher generated 24,576 NRD episodes. A second teacher, which outputs joint targets, was cloned from these episodes and refined in four PPO stages. The second to fourth stages added, in turn, a training-only limit of 2.5~s on the time that the cube may stay held in the air (used in the second stage only), a wrist-roll limit of 98$^\circ$, and a 10~mm lower table. The lower table compensates for a small height mismatch between the robot and its simulation model, likely from calibration or from the robot description. The second teacher labeled every camera student of this chain. Its fourth PPO stage labeled the released student. The camera student encodes an external and a wrist RGB image ($224 \times 224$ pixels) with the first three residual stages of a ResNet-18~\cite{he2016deep} per view, initialized from ImageNet weights. It adds the joint angles and rates and outputs a chunk of ten joint targets, of which five are executed per query. The student was trained by online DAgger in the NRD (Sec.~\ref{subsec:policy}), with images ray-traced from the NRD poses by the Newton backend of the batched renderer. Scene appearance was randomized in most training worlds.

\emph{Use of real data.} Two teleoperation recordings set the camera calibration and the scene appearance, and measurements on the robot set the table height. In the later rounds of student training, the training worlds added, in turn, randomized servo behavior (from robot timing logs: a gain scaled by 0.3--1, a first-order command lag of 20--150~ms, and a sag of up to 1.5$^\circ$ at the shoulder and elbow), the wrist-roll limit (from the motor range and two stalls on the robot), and the lower table. The wrist-roll limit and the lower table entered the teacher first, in its third and fourth PPO stages, and then the student round that each of these stages labeled. The servo behavior entered only the student. Each of these rounds responded to failures of the previous student on the robot.

\emph{Robot test.} In the stress test, the student ran on a real SO101 arm through the LeRobot interface~\cite{cadene2024lerobot}. A 30~mm cube was placed at many positions, 177--289~mm from the base axis and from $-47^\circ$ to $+40^\circ$ in angle about that axis (positive to the left), with the plate to the left or to the right of the cube. Both ranges were estimated from images and joint readings. The operator labeled each episode. An episode counts as placed when the cube rests on the plate. One further attempt, which stopped before the policy ran, is excluded.

\begin{table}[t]
  \centering
  \caption{SO101 pick-and-place on the real arm: stress test of the released camera student (six sessions). The 95\%
  Wilson intervals describe the placement proportions for all trials and for each plate position.}
  \label{tab:pickplace}
  \footnotesize
  \begin{tabular}{@{}lcc@{}}
    \toprule
    Episodes & Placed & 95\% interval \\
    \midrule
    All & \textbf{36/50 (72\%)} & 58--83\% \\
    Plate left of the cube & 19/23 (83\%) & 63--93\% \\
    Plate right of the cube & 17/27 (63\%) & 44--78\% \\
    \midrule
    \multicolumn{3}{@{}l}{Failures (14): carried without release 6; grasp failed 5; released short 3} \\
    \bottomrule
  \end{tabular}
\end{table}

\begin{figure}[t]
  \centering
  \includegraphics[width=\columnwidth]{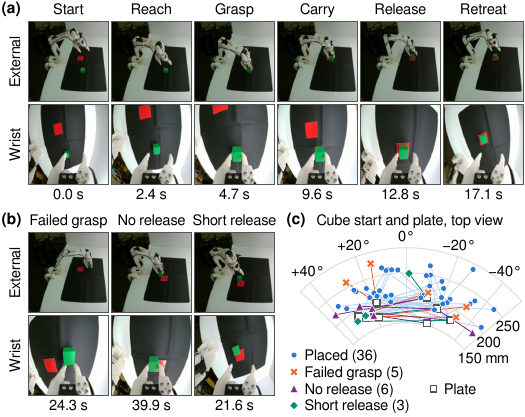}
  \caption{Camera student on the real SO101 arm, in the external and wrist images of the student (logged at
  112~pixels). (a) One placed episode, with the time from the start of the episode. (b) One example of each failure
  type: the jaws close short of the cube, the arm holds the cube at the plate until the time limit, and the arm
  releases the cube short of the plate. (c) Top view of the 50 stress-test episodes in polar coordinates about the
  base axis (positive angles to the left): the start position of each cube, marked by outcome, with a line to its
  plate.}
  \label{fig:pickplace}
\end{figure}

\emph{Results.} Placements succeeded less often with the plate to the right of the cube and for cubes close to the base. Five of the six episodes in which the arm carried the cube without releasing it, and all three in which it released the cube short of the plate, had the plate to the right (Fig.~\ref{fig:pickplace}).

\emph{Selection.} The stress-test student was chosen after a screening trial, in which six new candidate students and the previous robot student ran trial episodes on the real arm. The chosen student was fine-tuned from the previous robot student. The chosen student did not pass the simulation rule fixed for its training round, that is, the simulated checks that a student had to pass to be tried on the robot. It reached the robot under a later rule, written when its simulation results were known. The 50 stress episodes were new, but the choice of student used robot results, and the stress protocol was not fixed in advance. The 72\% therefore describes the selected student; it does not estimate the success of the selection procedure. Appendix~\ref{app:sel-arm} gives the screening trial, the two rules, and the placement count of the previous robot student.

\subsection{Go2 Lateral Walking on Sand}
\label{subsec:go2}

\begin{figure*}[t]
  \centering
  \includegraphics[width=\textwidth]{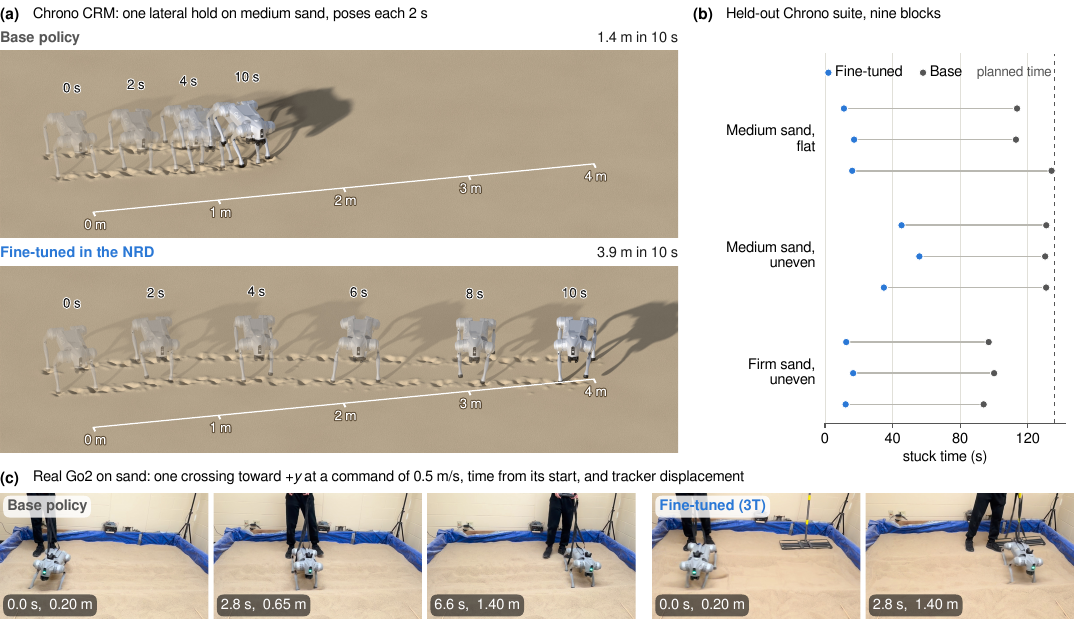}
  \caption{Go2 lateral walking on sand. (a) Chrono CRM, one lateral hold at 0.45~m/s toward $+y$ on medium flat
  sand, chosen as an example after the held-out results were known: recorded poses of the base policy and of the
  released fine-tuned policy every 2~s from the start of the command, drawn on the sand surface recorded at 10~s,
  with marks on the sand every 1~m. (b) Held-out suite: stuck time of the two policies in each of the nine realistic
  blocks (three realistic cells in three repeats), out of 136~s of planned lateral time per block. (c) Real robot: video frames
  of the base policy and of the released policy (3T in Fig.~\ref{fig:go2-real}), each from its traverse toward $+y$
  (the left of the robot) with the median crossing time. The labels give the time from the start of the crossing (the
  pass through 0.20~m) and the lateral displacement of the tracker; the crossing ends at 1.40~m. The middle frame of
  the base policy is at the crossing time of the released policy. The robot faces the camera, so $+y$ points to the
  right of the frames. All frames of a policy show the same part of the bed. A frame and its label agree to within
  0.1~s.}
  \label{fig:go2}
\end{figure*}

\begin{figure*}[t]
  \centering
  \includegraphics[width=\textwidth]{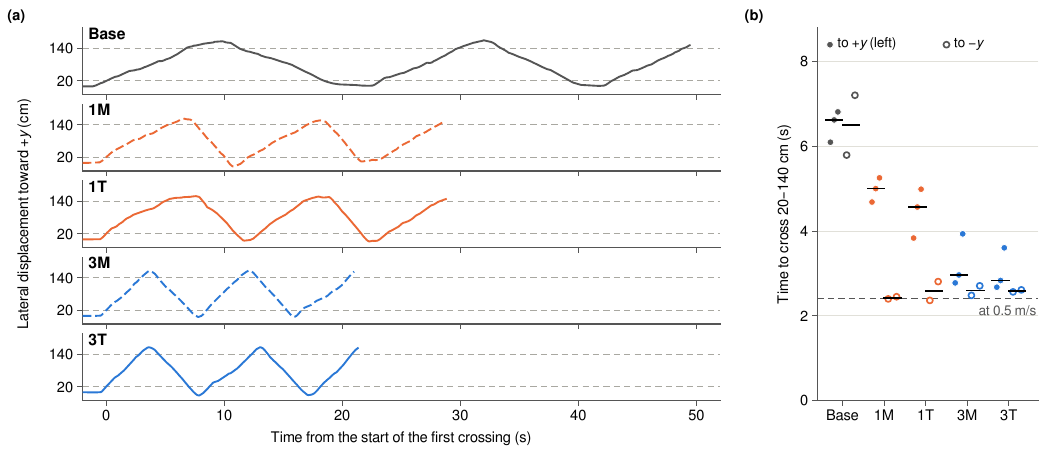}
  \caption{Real Go2 on sand at a lateral command of 0.5~m/s, one run of each policy on a track leveled before the
  run. The fine-tuned policies are those of Table~\ref{tab:architecture-policies}. Colors and line styles as in
  Fig.~\ref{fig:architecture}, gray for the base policy. (a) Lateral displacement toward $+y$ (the left of the
  robot) in the five scored traverses of each run, as recorded, against the time from the start of its first crossing (its
  pass through 20~cm). Each curve runs from 2~s before this start to 0.5~s after the end of the fifth crossing.
  Dashed gray lines mark the 20--140~cm band. (b) Time to cross the band in each traverse: filled
  circles toward $+y$ and hollow circles toward $-y$, each group in order of increasing time, with ticks at the
  medians. The dashed line marks the 2.4~s that the crossing takes at the commanded speed.}
  \label{fig:go2-real}
\end{figure*}

\emph{Outcome.} The test ran on a real Go2 on a sand bed. The lateral command was constant at 0.5~m/s, and the track was leveled before the run of each policy. For each policy, five traverses of the track are scored, three to the left of the robot and two to its right (see \emph{Robot test} below). The base policy took 5.8--7.2~s to cross 1.2~m sideways in each of its traverses. Four policies fine-tuned in NRDs, one in the NRD of each variant of Sec.~\ref{sec:architecture}, took 2.4--5.3~s in each of their 20 traverses (Figs.~\ref{fig:go2}(c) and~\ref{fig:go2-real}). At the commanded speed, the crossing takes 2.4~s. Every crossing of a fine-tuned policy was faster than every crossing of the base policy, and the released policy took 2.6--3.6~s. No policy fell. All four NRDs were fitted to MuJoCo Warp episodes on rigid ground and Chrono CRM episodes on sand together, so each policy was fine-tuned only in a model that merges two simulators.

\emph{The failure.} In Chrono CRM, the base policy (Sec.~\ref{subsec:systems}) stalls when it walks sideways on sand, and the simulation shows the mechanism (Fig.~\ref{fig:go2}(a)). The gait clock of the policy fixes the step rate at 1.67--1.68~Hz on both rigid ground and sand, so the lateral speed depends only on the step length. At a lateral command of 0.3~m/s on medium sand, the leading feet travel 1.8~cm sideways per step, against 10.2~cm on rigid ground.

\emph{The NRD.} The three Transformer networks of the Go2 NRD were trained from random weights in one job of 13,500 updates, on episodes of the base policy alone. The episodes are of three kinds: MuJoCo Warp episodes on a rigid plane with pushes, drops, and landings; Chrono CRM episodes with target noise and pushes; and CRM episodes with lateral holds of 10~s or more on flat and uneven beds and soft soils. Of the 384 lateral-hold episodes, 144 have an injected higher swing lift. The last 1,500 updates train on long rollouts with additional loss terms on lean and on stalls. In its acceptance gate (Secs.~\ref{subsec:systems} and~\ref{subsec:legged-dynamics}), the model passed the rule on the share of stalled 4~s windows, as the only one of four training seeds of the same recipe to do so. It missed two rigid-ground accuracy rules of the gate by small margins and was used under a written waiver (Appendix~\ref{app:sel-go2}).

\emph{Fine-tuning.} PPO started from exact copies of the actor, critic, and observation normalizers of the base policy. The recipe starts the NRD episodes with the CRM ground code from recorded Chrono states of the base policy: 30\% from states in which the base policy was stuck and 15\% from states on soft soil. For lateral commands, it weakens the term that anchors the policy to the base policy. It rewards a high foot swing and penalizes foot drag and lateral shortfall. The released policy is the first of the three PPO runs of the 3T in the architecture study (Sec.~\ref{subsec:arch-legged}). It was not chosen among runs (Appendix~\ref{app:sel-go2}).

\emph{Robot test.} We used a body-mounted tracker to time the robot's 1.2~m sideways crossings on sand (Appendix~\ref{app:sel-tracker}). The base policy and one fine-tuned policy of each variant of the architecture study (3T, 3M, 1T, and 1M; Sec.~\ref{sec:architecture}), from the first PPO run of that variant, ran on a real Go2 through the C++ deployment stack. The 3T policy is the released policy. The robot walked on the sand bed of the lab's indoor soil bin, 2.61~m wide and about 2.4~m long. The track, a straight strip of this bed, was leveled before the run of each policy, and the five runs started at the same place on it, within 5~cm. In a run, the robot walked sideways along the track to its left ($+y$), back to its right ($-y$), and so on. Each such walk of 1.5--1.7~m is a traverse. The first five traverses of each run are scored, three toward $+y$ and two toward $-y$. In every traverse, the operator held the lateral command at 0.5~m/s, the limit of the stack, and added a turn-rate command only in the rare cases in which the robot needed it to stay on the leveled track. In all five runs, the tracker stayed within about 10~cm of the straight line of the track. Each traverse is scored by its crossing time over the 20--140~cm band of the lateral displacement, which is measured from the standing position at the start of the run. The band leaves out the reversals at the two ends of the track. Toward $+y$, the crossing time runs from the last pass of the displacement through 20~cm to its first arrival at 140~cm, and toward $-y$ from the last pass through 140~cm to the first arrival at 20~cm. All 25 scored traverses are shown in Fig.~\ref{fig:go2-real}. The operator held a safety strap that is attached to the robot. The strap is visible in the video frames of Fig.~\ref{fig:go2}(c). The strap was a guard against falls and did not take the weight of the robot in any run.

The base policy crossed the band in 6.1--6.8~s toward $+y$ and in 5.8--7.2~s toward $-y$, that is, at 0.33--0.41 of the commanded speed (Fig.~\ref{fig:go2-real}). Toward $-y$, the four fine-tuned policies crossed in 2.4--2.8~s, at 0.85--1.02 of the commanded speed. Toward $+y$, the policies from the three-network NRDs took 2.7--3.9~s (medians 2.8 and 3.0~s), and those from the one-network NRDs 3.8--5.3~s (medians 4.6 and 5.0~s; Table~\ref{tab:architecture-policies}, Sec.~\ref{subsec:arch-legged}). The median crossing times of the fine-tuned policies were \mbox{0.43--0.76} times that of the base policy toward $+y$ and \mbox{0.37--0.40} times toward $-y$. The base policy was equally slow in both directions (medians 6.6 and 6.5~s). In the medians, the one-network policies took 1.8 and 2.1 times as long toward $+y$ as toward $-y$, and the three-network policies 1.1 times as long. In the held-out Chrono suite, the released policy also made less lateral progress toward $+y$ than toward $-y$ (Table~\ref{tab:go2}).

Total time and median crossing time toward $+y$ give the same ordering by group. The three-network policies were fastest, followed by the one-network policies and then the base policy. From the start of the first crossing to the end of the fifth, reversals included, the 3M took 20.5~s, the 3T 20.8~s, the 1M 28.2~s, the 1T 28.3~s, and the base policy 48.9~s. Over this time, the lateral path of each run was 7.6--8.1~m long. The five crossings alone took 14.3~s (3T), 14.9~s (3M), 18.6~s (1T), 19.8~s (1M), and 32.5~s (base policy).

\emph{Held-out Chrono suite.} A held-out suite of Chrono CRM simulations evaluates the released policy, with the base policy as reference. The suite uses new seeds, and its gates, the pass-or-fail criteria reported below, were registered before any fine-tuned policy ran on it. Each cell of the suite is one combination of sand and bed: the realistic cells are medium flat, medium uneven, and firm uneven sand, and a soft soil serves as a stress test. Each realistic cell has eight commands in three repeats (72 episodes per policy in total): seven lateral commands at 0.35--0.45~m/s, among them a reversal, a hold with a turn rate, and a diagonal, and one forward reference at 0.35~m/s. The repeats shift only the phase of the policy (by 0, 5, and 15~ms), not the soil. All seven lateral commands contribute to stuck time. After a 0.5~s settling period at each command change, we count the union of 1~s windows in which mean lateral speed in the commanded direction is below 40\% of the commanded lateral speed. After a fall or an early stop (the episode ends before its planned end), the rest of the lateral hold counts as stuck.

\begin{table}[t]
  \centering
  \caption{Go2 on sand: the base policy and the released fine-tuned policy in the held-out Chrono CRM suite. Stuck
  time is the mean over three repeats, in seconds out of the 136~s of
  planned lateral time of a block. The stuck-time ratio divides the fine-tuned value by the base value.}
  \label{tab:go2}
  \footnotesize
  \setlength{\tabcolsep}{3pt}
  \begin{tabularx}{\columnwidth}{@{}Yccc@{}}
    \toprule
    Cell & Base (s) & Fine-tuned (s) & Ratio \\
    \midrule
    Medium sand, flat & 120.2 & 14.8 & 0.12 \\
    Medium sand, uneven & 130.7 & 45.3 & 0.35 \\
    Firm sand, uneven & 96.9 & 13.8 & 0.14 \\
    \midrule
    Realistic cells & & & \textbf{0.213} \\
    \midrule
    Quantity & Base & Fine-tuned & \\
    \midrule
    Lateral progress / command$^{a}$, $+y$; $-y$ &0.17; 0.20 & 0.68; 0.94 & \\
    Wrong-way segments, soft sand toward $-y$ (of 16)$^{b}$ & 0 & 4 & \\
    Power; action rate (relative)$^{c}$ & 1.00; 1.00 & 1.64; 1.44 & \\
    \bottomrule
    \multicolumn{4}{@{}p{0.98\columnwidth}@{}}{$^{a}$Realistic cells, each direction: the lateral progress along the command, summed over the segments (the parts of the lateral commands in that direction), divided by the commanded lateral distance summed over the same segments. $^{b}$A segment is wrong-way when the net progress of the robot along the command is below $-0.10$~m. $^{c}$The two cost ratios compare mean mechanical power and RMS action rate with the corresponding base policy values on the realistic cells (72 episodes).}
  \end{tabularx}
\end{table}

The released policy had less stuck time than the base policy in each of the nine realistic blocks (three realistic cells in three repeats; Fig.~\ref{fig:go2}(b)). Over the realistic cells, its stuck time was 0.213 of the base value (Table~\ref{tab:go2}). Toward $+y$ and $-y$, the stuck-time ratios were 0.30 and 0.12. The released policy fell in 6 of the 72 realistic episodes, five on medium uneven sand and one on firm uneven sand; the base policy fell in none. The uneven beds carry berms 3--5~cm high across the path every 1.1~m and mounds and dips of 2--4~cm. On medium flat sand, the released policy fell in none of its 24 episodes. The robot test ran on a leveled track, where no policy fell; it did not cover uneven sand.

On the soft stress soil, the released policy moved the wrong way in 4 of 16 segments toward $-y$ and stopped early in 15 of 32 episodes (the base policy in 16). The released policy passed the stuck-time gate but missed the gates for wrong-way motion on soft sand and early stops on the realistic cells. Both cost ratios exceeded the registered limit of 1.25 (Table~\ref{tab:go2}).

On rigid ground in MuJoCo, the released policy tracked 120 development paths with 0.859 of the base policy's tracking loss (95\% interval 0.838--0.880 from 10,000 paired bootstrap resamples of paths stratified by command family), with no fall and at 1.21 times the power of the base policy. To check that fine-tuning on sand did not degrade walking on rigid ground, the four fine-tuned policies also walked on a rigid floor with the real robot, in unscored tests: none fell, and the only defect seen was a brief jitter when a lateral command stopped abruptly.

A separate acceptance check ran the base policy and ten earlier PPO fine-tunes in the Go2 NRD and in Chrono CRM. Each policy ran 384 NRD rollouts of 4~s on each of three soils. Only one of these 12,672 rollouts, by the base policy on soft soil, ended in a fall. The NRD overestimated the gains of fine-tuning on sand. The gain of a policy is its lateral progress per unit command minus that of the base policy on the same soil. On average, the gain in the NRD exceeded the gain in Chrono by 0.28 (a difference of the ratio, not a relative difference), and on soft sand by 0.49.

\section{Discussion}
\label{sec:discussion}

\subsection{What Each Evaluation Level Shows}
\label{subsec:levels}

The three evaluation levels of this paper answer different questions. Open-loop rollouts on test episodes show what an NRD reproduces on the distribution of its training data. These rollouts do not show that the model suffices for control.

Closed-loop tests in the source simulator decide whether the NRD is accurate enough to train a given policy. The scores that an NRD itself gives a trained policy are a weaker signal: the Go2 NRD overestimated the gains of PPO policies in lateral progress per unit command, and the source simulator confirmed these gains only in part (Sec.~\ref{subsec:go2}).

Hardware tests add a further gap, between the source simulator and the robot, and their failures point to the part of the chain that lacks fidelity. On the SO101 arm, most failures happened at release or at the grasp (Sec.~\ref{subsec:pickplace}). On the real Go2, all four fine-tuned policies crossed the leveled sand track faster than the base policy in both directions (Sec.~\ref{subsec:go2}).

\subsection{Data Coverage}
\label{subsec:coverage}

Section~\ref{subsec:policy} gives two remedies for policies that visit states the NRD data do not cover: add source-simulator episodes of intermediate policies to the NRD data, or keep the policy near the data. The two manipulation systems, push-T and pick-and-place, used the first remedy. The two legged systems used the second.

Without the policy episodes, training of the pick-and-place teacher was less stable. An NRD was fine-tuned like the pick-and-place policy NRD but without its 19,231 policy episodes, and the first PPO teacher was trained with the same three PPO seeds in this NRD and in the policy NRD, in runs separate from those of Table~\ref{tab:architecture-policies}. The teachers trained in the NRD without policy episodes solved 0.0, 7.4, and 63.3\% of 256 development tasks in MuJoCo, against 98.0, 98.8, and 97.7\% for the teachers trained in the policy NRD. With a second fine-tuning seed of the NRD without policy episodes, one PPO run solved 99.2\%. The camera student of the teacher--student chain built on the 63.3\% teacher placed the cube within 15~mm and 15$^\circ$ of the goal in 74.75\% of 400 new MuJoCo tasks, against 98.75\% for the chain with the policy episodes. Under a lenient rule, which only requires that the cube, after a lift, is released at rest with its center inside a 50~mm square around the goal, the two chains reached 90.5 and 99.25\%.

\subsection{Computational Cost}
\label{subsec:compute}

Table~\ref{tab:compute} collects the measured training times. The PPO runs advanced 288 to 3,520 simulated seconds per second of training time, including the policy updates. This is the measured rate of these runs, not a speedup over a simulator.

The NRD is not the fastest way to simulate every system. The rigid arm-and-cube scene of pick-and-place also has a GPU build of its source simulator, MuJoCo Warp. On one RTX 5090 with 16,384 worlds, MuJoCo Warp at the 0.5~ms physics step of the data advanced 161,100 steps of 20~ms per second, and the released policy NRD of this scene advanced 86,200 to 110,200 such steps per second. The pick-and-place system tests whether the NRD pipeline reaches a real robot, not whether the NRD is faster than its source simulator.

A preliminary comparison trained pick-and-place state policies in three environments: the policy NRD, MuJoCo Warp, and a rule-based kinematic world without contact dynamics. The comparison used few seeds, and its policies were tested once, on 200 new MuJoCo tasks fixed before the test. State policies from one PPO recipe solved 96.5, 97.0 (the policy used as the first PPO teacher of Sec.~\ref{subsec:pickplace}), and 97.5\% of the tasks when trained from scratch in the policy NRD. They solved 94.0 and 97.0\% when trained in MuJoCo Warp, and 91.5 to 94.0\% (three seeds) when trained in the kinematic world. The data of the policy NRD hold MuJoCo episodes of these five policies trained in MuJoCo Warp and in the kinematic world, recorded on other tasks.

What an NRD supplies is many independent policy-training worlds. These worlds matter for source simulators that advance one scene per run. Where a batched simulator exists, the NRD offers a different property: one model can merge the episodes of several solvers, as the Go2 model does for MuJoCo Warp on rigid ground and Chrono CRM on sand (Sec.~\ref{subsec:go2}). The NRD step is the inference of a neural network, which gains from progress in inference hardware and software.

\begin{table}[t]
  \centering
  \caption{Measured training times on one GPU. Simulated time counts all PPO environment steps. The pick-and-place
  policy-training times run to the checkpoint that was used and cover the PPO and online-DAgger stages.}
  \label{tab:compute}
  \footnotesize
  \setlength{\tabcolsep}{3pt}
  \begin{tabularx}{\columnwidth}{@{}L{1.9cm}L{1.9cm}Y@{}}
    \toprule
    System & NRD training & Policy training \\
    \midrule
    Bouncing ball & 4.5~h (MI350X) & -- \\
    Pool & 5.0~h (MI350X) & -- \\
    SO101 push-T & 5.9~h (MI350X)$^{a}$ & PPO 4.0~h (MI350X); 2.56~B NRD steps; 51.1~M simulated s \\
    G1 walking & 4.9~h (MI350X) & PPO, two seeds: 4.2~h (MI300X) and 3.1~h (MI350X); 1.25 and 1.32~B steps \\
    SO101 pick-and-place & Base NRD 8.5~h; policy NRD 1.6~h (MI350X) & First PPO teacher 3.1~h; four PPO stages of the joint-target teacher 2.1~h in total; camera student, five stages of online DAgger, 3.5~h in total (MI350X; one student stage on an MI300X) \\
    Go2 on sand & 2.4~h (MI350X) & PPO 8.5~min (A100); 7.4~M steps; 0.15~M simulated s \\
    \bottomrule
    \multicolumn{3}{@{}p{\columnwidth}@{}}{$^{a}$A scripted-push NRD of Sec.~\ref{subsec:push-dynamics}. The push-T policy NRD was
    trained in a first run of 5.7~h and seven warm-started runs of 59 to 67~min each (MI350X).}
  \end{tabularx}
\end{table}

\subsection{Limitations}
\label{subsec:limits}

Each system has its own NRD, trained on data from its own source simulator; the shared element is the network design and step rule, not a model. Training requires contact labels for each pair, which simulators provide and sensors rarely do. The switch of the collision network passes no gradient, which suits model-free policy training but not planners that differentiate through the model. No geometry enters the networks, so a new object or terrain needs new data, and the candidate pairs of a system must be listed in advance. The G1 NRD knows only a flat floor, so its plank courses depend on task rules that use geometry outside the learned step. Rare events remain hard: in whole-episode rollouts, the two G1 NRDs found 12 and 23 of the 36 recorded falls. The hardware tests used one robot of each type in one laboratory. The pick-and-place student was chosen after a screening trial of candidate students on the real arm. The Go2 hardware test covered one sand bed and one lateral command (0.5~m/s), with five scored traverses per policy. In the held-out Chrono tests on medium and firm sand, the released policy reduced stuck time to 21.3\% of the base value while using 64\% more mechanical power on average (Table~\ref{tab:go2}). Future work could train policies to track the commanded speed while minimizing energy use per meter traveled. Finally, the architecture study compares complete training recipes, which differ in more than the number of networks. Section~\ref{subsec:arch-variants} states how they differ.

\section{Conclusion}
\label{sec:conclusion}

A contact-aware NRD divides each model step into three parts: the motion of each body without switching contacts, the decision of which contacts are active, and the response to each active contact. The decision is a learned switch for each candidate pair, and the response is a velocity correction that adds to the motion of each body. A comparison with single networks of the same size, in which each model was trained with its own complete recipe, showed where this structure pays. A resting pool ball waited for its impact. Before the earliest contact of the test shots, the median position error of this ball was 0.0004~mm with three networks. The single networks had shifted the ball to the side to which the impact would push it in 83--84\% of the shots, against 50\% for a drift that ignores the shot. The three-Transformer model kept a grasped cube near its true angle: after 1~s, its 95th-percentile error of the cube angle was 3.2$^\circ$, against 16.1 and 20.2$^\circ$ for the single Transformer and the single MLP. In pick-and-place, the first PPO teachers (state policies at the start of the teacher--student chain) trained in the three-Transformer NRD solved 251--253 of 256 development tasks in MuJoCo, against about 30 at most for a one-network model and at most 5 for the three-network MLP model. However, for walking on the G1, a single Transformer had the lower open-loop error, and on sand the order of the Go2 models changed with the rollout horizon. With Transformer trunks, the split into three networks paid where contacts are discrete events and in a grasp; the pick-and-place policy result holds for a policy pipeline built for the three-Transformer model.

Policies trained only inside the frozen NRDs transferred to their source simulators. A push-T policy reached 694 of 784 goals of the five trained goal types in the sealed Chrono test. A G1 footstep policy completed on average 98.1\% of 320 final-test courses in MuJoCo, although the G1 NRD saw only a flat floor and part of the courses cross planks. A camera student trained on images rendered from NRD poses and selected in a real-arm screening trial placed a cube in 36 of 50 stress-test trials on a real SO101 arm. On a real Go2 on sand, at a constant lateral command of 0.5~m/s, four policies fine-tuned in NRDs crossed 1.2~m sideways in 2.4--5.3~s. The base policy from which they were fine-tuned took 5.8--7.2~s. Five crossings and the four reversals between them took the two policies from the three-network NRDs 21~s each, the two from the one-network NRDs 28~s each, and the base policy 49~s. No policy fell. All four NRDs merge the episodes of two simulators, MuJoCo Warp on rigid ground and Chrono CRM on sand. Whether the NRD data covered the states that the policies visit, and not only open-loop accuracy on scripted episodes, affected where a model could be trusted. In pick-and-place, without the policy episodes, training of the teacher was less stable.

\appendix
\titleformat{\section}[block]{\sectionfont}{Appendix \thesection.}{0.45em}{\MakeUppercase}
\section{Training and Selection Details of the Architecture Study}
\label{app:architecture}

The single loss of Sec.~\ref{subsec:arch-variants}, used for the one-network models of the ball, pool, push-T, and G1 systems, adds its one-step term and its rollout term with no balancing between them. In the one-step loss, each channel has one fixed scale (the RMS of its one-step change in the training data), and contact steps fill half of each batch. The rollout loss uses the same scales.

The push-T 3M, 1T, and 1M were trained on the 144,112 training episodes of the final data set of the push-T 3T. For the ball, pool, push-T, and G1 systems, the 3M and the one-network models were trained with a second implementation of the training code, which the 3T models did not use. The policy episodes of the pick-and-place data (Sec.~\ref{subsec:pickplace}) come from seven PPO policies. Two of these policies were trained in a 3T NRD, and none in an NRD of another variant.

Checkpoints were selected on validation episodes, except for Go2, where the last checkpoint of each run was kept. The one-network models of the ball, pool, push-T, G1, and pick-and-place systems were selected with the score of Sec.~\ref{subsec:training} without its contact-event terms (pick-and-place: also without its lift and drop terms). The linear paths of the one-network models were chosen with the comparisons on the test episodes in view, so the test episodes informed this design choice.

For G1, the validation scores of the stored checkpoints rank the four variants in the same order as the test scores. For push-T, the p95 errors of the T position at 4~s on validation episodes give another order (Sec.~\ref{subsec:arch-impacts}). On 1,500 validation episodes, these errors are 25.8, 27.3, and 61.9~mm for the 1T, 1M, and 3M; on 2,500 validation episodes, the same error of the 3T is 37.7~mm. The corresponding medians are 2.10, 2.06, 6.77, and 1.53~mm.

\section{Selection and Processing Records of the Hardware Studies}
\label{app:selection}

\subsection{Pick-and-Place Student}
\label{app:sel-arm}

In the screening trial of Sec.~\ref{subsec:pickplace}, six new candidate students and the previous robot student ran on the real arm before the stress test: each new candidate ran four episodes, and the previous robot student ran eight. Together they placed the cube in 22 of 32 episodes, and the chosen student placed it in 4 of 4. The chosen student did not pass the simulation rule fixed for its training round. Under that rule, it placed 3.5\% of the cubes on the nominal simulated table, for which it was not trained (it was trained for a table 10~mm lower, as measured on the robot). In a second table-height check, with the measured table raised by 3~mm, it placed 94 of 224 simulated cubes, against a threshold of 144.9 placements: the 162 placements of the previous robot student in the same check, minus a noise tolerance of 17.1. A later rule, written when the simulation results of this student were known, exempted students trained for the lower table from the nominal-table check and lowered the threshold of the second check to 90 placements. Under this later rule, the student reached the robot as an optional fifth candidate. The previous robot student, from which the selected student was fine-tuned, placed 19 of 28 cubes in other episodes, over four days that include the stress-test day. Without two placements noted as off the mat or in the wrong spot, it placed 17 of 28. The counts of the previous student and the 36 of 50 of the selected student therefore do not establish an improvement.

\subsection{Go2 NRD and Released Policy}
\label{app:sel-go2}

\emph{NRD.} In the acceptance gate of Sec.~\ref{subsec:legged-dynamics}, the gap between the Go2 NRD and Chrono in the share of stalled 4~s windows was 0.210, within the limit of 0.239. The NRD missed two rigid-ground accuracy rules by small margins, and the written waiver covered both: the velocity error was 0.0468~m/s against a limit of 0.0444~m/s, and the roll and pitch error was 0.0248~rad against a limit of 0.0241~rad.

\emph{Released policy.} The released policy is the first of the three PPO fine-tuning runs that the architecture study made in this NRD. It was not selected among runs: it was fixed as the released policy before its held-out results were known, and it ran the held-out suite once.

\subsection{Tracker Processing of the Go2 Robot Test}
\label{app:sel-tracker}

A SteamVR tracker on the body of the robot, seen by one base station, recorded its pose at 60~Hz. The lateral displacement is the projection of the tracker's floor position onto the direction of travel, which is common to all runs, measured from the standing position of each run. The crossing times of Sec.~\ref{subsec:go2} are computed from this displacement after a 0.6~s moving average. With moving averages of 0 to 1.0~s, the crossing time of each traverse varies by 0.12~s at most. The tracker files, the videos, and the processing script are released~\cite{ZhangContactNRDmetadata}.

\section*{Data and code availability}
The data sets, NRD and policy checkpoints, evaluation records, robot recordings, and code of the six systems are listed in a reproducibility folder~\cite{ZhangContactNRDmetadata}, which gives the location, pinned revision, and SHA-256 checksum of each listed file. The Go2 records include test data and videos. The scripts of the folder download these files, recompute tabulated results from the released records, and run the tests of the released NRDs on a GPU. Some code is not released in full. First, the 3M, 1T, and 1M models of the architecture study (three networks with MLP trunks, one Transformer network, and one MLP network) for the ball, pool, push-T, and G1 systems were trained and scored with a code base that is not public, but their models, scores, and error-against-time files are released. Second, in the pick-and-place study, the base NRD, the collector of the 26,763 scripted-expert episodes, and three teacher stages (the first teacher's 24,576 episodes and the cloning and first PPO stage of the second teacher) ran on uncommitted code. The release gives a code snapshot of the first two and, for the teacher stages, the recipe and the commit closest to the code that ran. The training code of the policy NRD, the other teacher stages, and the camera student is released. For the initial training stage of the student and the first three of its five online DAgger stages, the commit is inferred from run records. The estimated cube and plate positions are available. The estimation script is unpublished.

\section*{Acknowledgment}
The authors thank Prof.~Darryl Thelen and the former laboratory of Prof.~Xiaobin Xiong, University of Wisconsin--Madison, for access to the Unitree Go2 robot. This work used computing resources made available through the AMD University Program (AUP) AI \& HPC Cluster. Claude (Anthropic) was used to draft and edit the text of all sections, to check the printed values against the released records, and to rerun part of the evaluation. Codex (OpenAI) reviewed the shortened text and corrected the citations. Claude and Codex were also used to write parts of the training, evaluation, and figure code. The authors reviewed all content and take responsibility for it.

\begingroup
\fontsize{8}{9.4}\selectfont
\setlength{\labelsep}{0.4em}
\let\originalbibliography\thebibliography
\renewcommand{\thebibliography}[1]{\originalbibliography{#1}\interlinepenalty=10000\relax\setlength{\itemsep}{1.6pt}\setlength{\parsep}{0pt}\setlength{\parskip}{0pt}\setlength{\rightskip}{0pt plus 1.5em}}
\def\cprime{$'$}

\endgroup

\end{document}